\documentclass{article} 
\usepackage{iclr2027_conference,times}

\usepackage{amsmath,amsfonts,bm}

\def\eqref#1{equation~\ref{#1}}

\def\1{\bm{1}}

\DeclareMathAlphabet{\mathsfit}{\encodingdefault}{\sfdefault}{m}{sl}
\SetMathAlphabet{\mathsfit}{bold}{\encodingdefault}{\sfdefault}{bx}{n}

\usepackage[
    colorlinks=true,
    citecolor=mycitecolor,  
    linkcolor=mylinkcolor, 
    urlcolor=myurlcolor,  
]{hyperref}
\usepackage{url}

\usepackage{array}
\usepackage{graphicx}
\usepackage[table]{xcolor}
\usepackage{arydshln}
\usepackage{multirow}
\usepackage{bbding}
\usepackage{pifont}
\usepackage{caption}
\usepackage{wrapfig}
\usepackage{titletoc}
\usepackage{algorithm}
\usepackage{algpseudocode}
\usepackage[most]{tcolorbox}
\usepackage{enumitem}

\title{Look Closer, Segment Better: Query-Guided Visual Token Unfolding}

\author{Wenbin Liao \hspace{1em} Heyu Sun \hspace{1em} Xinyuan Liu \hspace{1em} Hao Zhu \\
Institute of Computing Technology, Chinese Academy of Science \\
School of Computer Science and Technology, University of Chinese Academy of Sciences \\
\texttt{\{liaowenbin23z, sunheyu25s, liuxinyuan21s, zhuhao22z\}@ict.ac.cn} \\
\And
Feng Dai \thanks{Corresponding Author} \\
Institute of Computing Technology, Chinese Academy of Science \\
\texttt{fdai@ict.ac.cn}
}

\definecolor{headergray}{HTML}{D9D9D9}
\definecolor{methodgray}{HTML}{E0E0E0}
\definecolor{bodygray}{HTML}{F3F3F3}
\definecolor{oursbg}{HTML}{EDF4FF}
\definecolor{mylinkcolor}{RGB}{255, 92, 59}
\definecolor{mycitecolor}{RGB}{47, 129, 240}
\definecolor{myurlcolor}{RGB}{47, 129, 240}

\newcommand{\eg}{\textit{e.g.}}

\newcommand{\pub}[1]{\color{gray} #1}
\newcommand{\yes}{\checkmark}
\newcommand{\no}{\ding{55}}
\newcommand{\Figure}{\textcolor{mylinkcolor}{Figure}}
\newcommand{\Table}{\textcolor{mylinkcolor}{Table}}
\newcommand{\Algorithm}{\textcolor{mylinkcolor}{Algorithm}}
\newcommand{\Appendix}{\textcolor{mylinkcolor}{Appendix}}
\newcommand{\Sec}{\textcolor{mylinkcolor}{\S}}
\newcommand{\Example}{\textcolor{mylinkcolor}{Example}}

\newcounter{prompt}

\newcommand{\prompt}[2][]{%
\begin{tcolorbox}[
  enhanced,
  colback=mycitecolor!8!white,
  colframe=mycitecolor,
  leftrule=2mm,
  rightrule=0mm,
  toprule=0mm,
  bottomrule=0mm,
  arc=0mm,
  left=5pt,
  right=5pt,
  top=5pt,
  bottom=5pt,
  breakable,
  leftlower=2mm,
  leftupper=2mm,
  before upper={%
    \refstepcounter{prompt}%
    \if\relax\detokenize{#1}\relax\else
      \label{#1}%
    \fi
  }
]
  \small
  #2
\end{tcolorbox}%
}

\iclrfinalcopy 
\begin{document}

\maketitle

\begin{abstract}
Multimodal large language models (MLLMs) demonstrate strong vision–language understanding capabilities, yet precise pixel-level segmentation remains challenging. Existing methods primarily focus on mask representation and generation, while the visual tokens fed into the large language model are typically spatially compressed, weakening local details and limiting segmentation accuracy for complex objects. To address this issue, we propose query-guided {\bf \textit{V}}isual {\bf \textit{T}}oken {\bf \textit{U}}nfolding ({\bf \textit{VTU}}), which enables fine-grained visual tokens to directly perform in vision–language interaction before mask prediction. {\bf \textit{VTU}} first processes coarse-grained visual tokens to achieve a global understanding of the image and the text query, and employs a lightweight router to select tokens for unfolding. The corresponding tokens are inserted before the segmentation token, allowing the segmentation representation to integrate global context and local details. We further introduce router supervision targeting mixed-region and a simple-sample skipping strategy to incorporate informative tokens while reducing unnecessary unfolding. Extensive experiments demonstrate that {\bf \textit{VTU}} achieves state-of-the-art performance across multiple segmentation tasks and different model scales with only a small number of additional visual tokens, while remaining competitive on general visual understanding tasks. Project link: \url{https://github.com/set-path/VTU}.
\end{abstract}

\section{Introduction}
Multimodal Large Language Models (MLLMs) integrate visual perception with the language understanding and reasoning capabilities of Large Language Models (LLMs), achieving substantial progress in image captioning, visual question answering, and instruction following~\citep{Liu_2024_CVPR,Chen_2024_CVPR,ICLR2025_e78457d4}. As research advances from image-level understanding toward fine-grained visual interaction, recent studies have explored the application of MLLMs to language-guided image segmentation~\citep{text4seg,himtok,read}. However, MLLMs were originally designed primarily for text generation, and extending their capabilities to dense pixel-level prediction with precise spatial structure remains a significant challenge.

\begin{figure}[t]
\centering
\includegraphics[width=\linewidth]{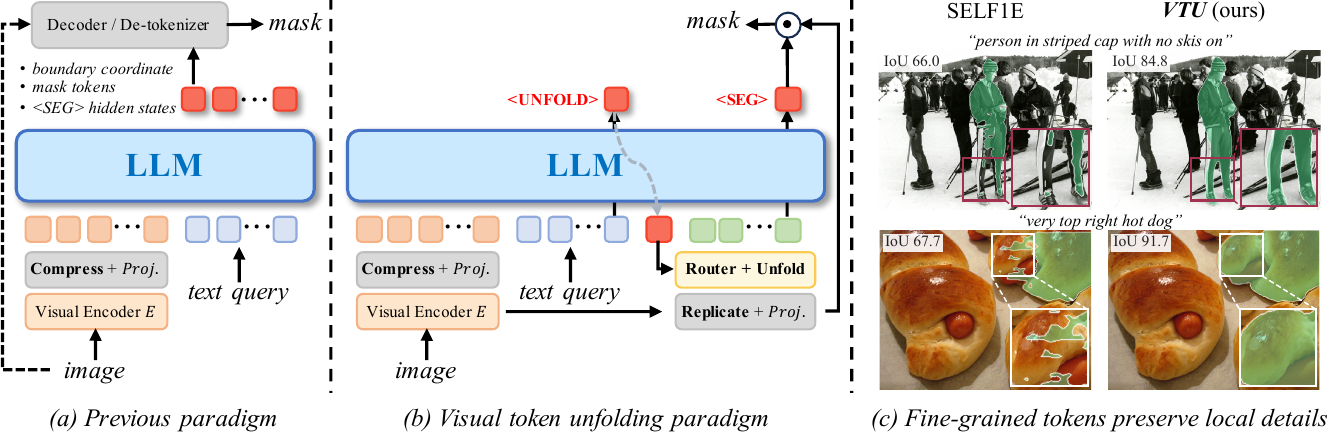}
\caption{(a) Existing MLLM-based segmentation with coarse-grained visual tokens. (b) Our method unfolds fine-grained visual tokens and introduces them into the LLM before mask generation. (c) Incorporating these fine-grained tokens improves the segmentation of local details, producing more complete masks as illustrated in the zoomed-in regions.}
\label{fig:introduction}
\end{figure}

Recent MLLM-based segmentation methods generally follow two paradigms. As shown in \Figure~\ref{fig:introduction}\textcolor{mylinkcolor}{(a)}, some works encode masks as structured sequences (\eg, boundary coordinate, mask tokens) and learn to generate them through \textit{next-token-prediction}, naturally integrating segmentation into the language modeling objective~\citep{VistaLLM,alto,samtok,stamp}. Other methods introduce special segmentation tokens and use their hidden states to predict masks through external mask decoders or the inherent visual features of the MLLM~\citep{lisa,read,ufo,next-chat,self1e}. While these methods primarily focus on mask representation and generation, the exploration of visual features fed into LLMs to support precise segmentation remains insufficient. Prior studies indicate that MLLMs still fail to fully exploit fine-grained and multi-level information within visual encoders, and their visual representations suffer from limited spatial precision in dense prediction tasks~\citep{versavit,mllmseg, denseconnector,mmfuser}. To reduce the computational overhead, MLLMs compress the spatial resolution of visual features extracted by the visual encoder through pixel shuffle or feature projection, thereby decreasing the number of visual tokens fed into the LLM~\citep{internvl1.5,qwen2-vl}. Although such coarse-grained tokens might support the segmentation of simple objects, the degradation of local details often hinders precise boundary delineation when dealing with complex contours and regions with mixed foreground and background.

A closely related work is SELF1E~\citep{self1e}, which preserves and enhances uncompressed fine-grained tokens from the visual encoder to strengthen the model’s perceptual capability, and then generates masks by computing dot products between these features and the hidden representation of a special segmentation token. However, the visual representations fed into the LLM remain spatially compressed coarse-grained visual tokens. As shown in \Figure~\ref{fig:introduction}\textcolor{mylinkcolor}{(c)}, the resulting segmentation tokens inevitably suffer from insufficient perception of local details, which limits the model’s capacity to perform precise segmentation on complex regions.

This motivates the following question: {\bf \textit{Can the LLM selectively access fine-grained visual evidence conditioned on the query before predicting a mask?}} To this end, we propose query-guided {\bf \textit{V}}isual {\bf \textit{T}}oken {\bf \textit{U}}nfolding ({\bf \textit{VTU}}), as illustrated in \Figure~\ref{fig:introduction}\textcolor{mylinkcolor}{(b)}. Specifically, we first allow MLLMs to establish a global semantic understanding based on coarse-grained visual tokens and the text query, and to generate a newly designed special token, namely the unfolding token \texttt{<UNFOLD>}. We then design a lightweight router module that uses the hidden state of \texttt{<UNFOLD>} as a query to compute relevance scores for all coarse-grained visual tokens, and applies threshold filtering to obtain a set of candidate tokens. We further apply top-$K$ selection to filter the final tokens to unfold and control the number of additional visual tokens. Next, we retrieve the fine-grained visual tokens corresponding to these selected tokens and insert them after \texttt{<UNFOLD>}. The model then generates the segmentation token \texttt{<SEG>}, allowing its hidden representation to incorporate local details from the selected regions for mask prediction. This mechanism preserves global context while enabling the model to adaptively select and utilize fine-grained visual evidence based on the text query. Extensive experimental results demonstrate that our method achieves consistent performance improvements across multiple segmentation tasks by introducing only a small number of additional visual tokens, with negligible additional inference latency.

The contributions of our work are summarized as follows:
\begin{itemize}
    \item We identify visual feature utilization limitations in MLLM-based segmentation methods, showing that relying only on compressed coarse-grained visual representations constrains complex-object segmentation.
    \item We propose {\bf \textit{VTU}}, a query-guided visual token unfolding mechanism that uses a lightweight router to select relevant coarse-grained visual tokens and injects their corresponding fine-grained features before generating the segmentation token, enabling local visual details to inform mask prediction while preserving global context.
    \item Extensive experiments demonstrate that our method achieves state-of-the-art (\textit{SOTA}) performance across multiple segmentation tasks and model scales with only a small number of additional visual tokens and negligible additional inference latency, while remaining competitive on general visual understanding tasks.
\end{itemize}

\section{Related Work}

\textbf{MLLM-based Image Segmentation.}
Recent studies have extended MLLMs to image segmentation, drawing on their language understanding and multimodal reasoning capabilities for pixel-level prediction~\citep{lmmmeets}. Several works represent \textit{sequence-as-mask} paradigm. For example, VisionLLM~\citep{visionllm} and VistaLLM~\citep{VistaLLM} represent object contours as coordinate sequences, Text4Seg~\citep{text4seg} converts masks into textual semantic descriptions, and HiMTok~\citep{himtok} and ALTo~\citep{alto} employ hierarchical and adaptive-length discrete mask tokens, respectively. Other works introduce special segmentation tokens. The pioneering work LISA~\citep{lisa} proposes the \textit{embedding-as-mask} paradigm, using the hidden representation of \texttt{<SEG>} to prompt SAM~\citep{sam,vip,tag} to generate the target mask. Subsequent studies extend this paradigm, PixelLM~\citep{pixellm} supports multi-object segmentation through multi-granularity segmentation tokens and a lightweight pixel decoder, while PSALM~\citep{psalm} accommodates diverse segmentation tasks through a unified input schema and mask queries. However, these studies primarily focus on mask representation and generation, leaving the visual features that are fed into LLMs for precise segmentation insufficiently explored.

\textbf{Visual Representation in MLLM.}
Some MLLMs compress encoded visual features before feeding them into the LLM, thereby reducing visual sequence length and computational cost. These coarse-grained representations perform well on tasks that rely on global semantic information, such as image captioning, but may not preserve sufficient spatial detail for accurate segmentation when applied to mask prediction. For example, VersaViT~\citep{versavit} demonstrates limitations of the MLLM vision encoders on semantic segmentation and depth estimation, while Dense Connector~\citep{denseconnector} and MMFuser~\citep{mmfuser} highlight that relying solely on high-level features of the vision encoder fails to fully exploit the rich visual information in other layers. MLLMSeg~\citep{mllmseg} fuses detailed features from the vision encoder with semantic features produced by the LLM, whereas SELF1E~\citep{self1e} preserves high-resolution features and incorporates LLM residual features to mitigate the effects of spatial compression on mask prediction. Nevertheless, they overlook that the visual features input to the LLM undergo compression, which inevitably degrades the capacity of segmentation representations for local-region segmentation. In contrast, our work focuses on the enhancement of visual information fed into the LLM. By selecting coarse-grained visual tokens and retrieving their corresponding fine-grained representations, we allow these representations to directly engage in subsequent vision-language interactions and furnish fine-grained visual evidence for the construction of segmentation representations.

\section{Method}
\begin{figure}[t]
\centering
\includegraphics[width=\linewidth]{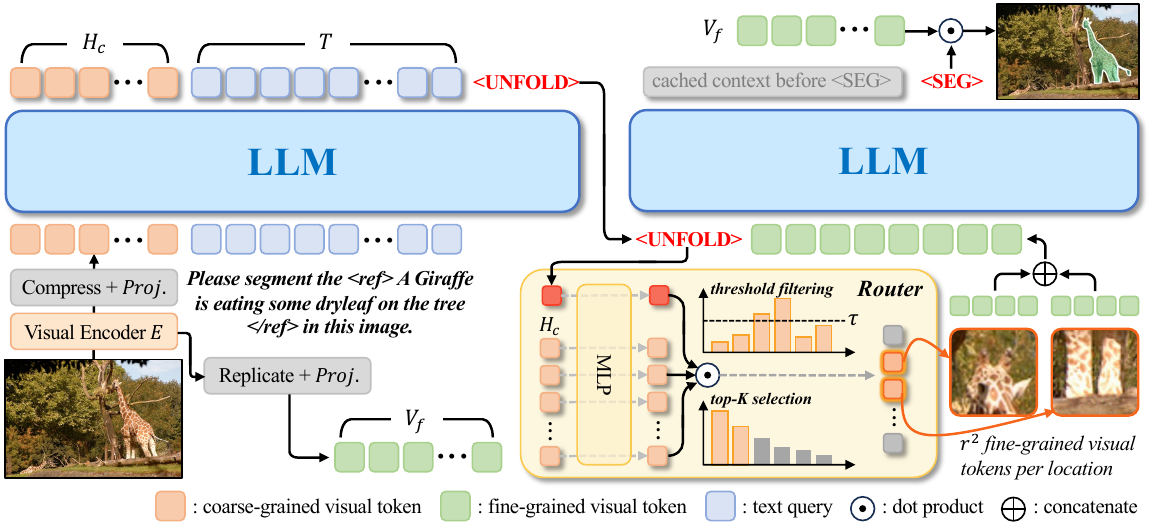}
\caption{Overview of our {\bf \textit{VTU}}. The MLLM processes coarse-grained visual tokens and the text query to generate \texttt{<UNFOLD>}. Next, a lightweight router selects coarse-grained visual tokens through threshold filtering and top-$K$ selection. The corresponding fine-grained visual tokens are inserted before \texttt{<SEG>}, enabling the segmentation representation to integrate global context and local details for mask prediction.}
\label{fig:overview}
\end{figure}

We propose {\bf \textit{VTU}}, which enables MLLMs to selectively introduce fine-grained visual features for image–language interaction. We first introduce the construction of coarse- and fine-grained visual representations (\Sec\ref{sec:preliminary}). Subsequently, we elaborate on global visual understanding and token routing mechanism (\Sec\ref{sec:visual_token_routing}), followed by fine-grained visual token unfolding for mask prediction (\Sec\ref{sec:visual_token_unfolding}). The overview of our method is illustrated in \Figure~\ref{fig:overview}. Finally, we introduce the construction of supervision labels for the router and the joint optimization objective (\Sec\ref{sec:training_objectives}).

\subsection{Preliminary}
\label{sec:preliminary}

Most MLLMs consist of a visual encoder $E$, a visual projector $P$, and an LLM. To reduce the computational overhead, MLLMs typically compress visual features spatially before feeding them into the LLM. Specifically, given an input image $I\in\mathbb{R}^{H\times W\times 3}$, the visual encoder $E$ first encodes it into visual features $F\in\mathbb{R}^{H_f\times W_f\times d_v}$, where $H_f$ and $W_f$ denote the spatial dimensions of the visual features, and $d_v$ is the embedding dimension.

Subsequently, a spatial compression operation (\eg, pixel shuffle~\citep{internvl1.5}) concatenates the visual features $F$ from $r\times r$ neighboring locations along the channel dimension. This operation reduces the spatial dimensions to $(H_f/r)\times(W_f/r)$ while increasing the channel dimension to $r^2d_v$:
\begin{equation}
 F\in\mathbb{R}^{H_f\times W_f\times d_v}
 \rightarrow
 F_c\in\mathbb{R}^{(H_f/r)\times(W_f/r)\times r^2d_v},
\end{equation}
where $r$ represents the spatial downsampling factor and $F_c$ denotes the compressed visual features. The projector $P$ then maps $F_c$ to the semantic space of the LLM:
\begin{equation}
 V_c=P(F_c)\in\mathbb{R}^{N_c\times d},\quad N_c=\frac{H_fW_f}{r^2},
\end{equation}
where $N_c$ indicates the number of coarse-grained visual tokens. To mitigate the limitations caused by the reduction in spatial resolution, we follow SELF1E to preserve the original visual features $F$ produced by the visual encoder $E$. First, the visual feature at each spatial location is replicated $r^2$ times along the channel dimension, expanding the embedding dimension from $d_v$ to $r^2d_v$:
\begin{equation}
 F\in\mathbb{R}^{H_f\times W_f\times d_v}
 \rightarrow
 F_r\in\mathbb{R}^{H_f\times W_f\times r^2d_v},
\end{equation}
where $F_r$ denotes the replicated visual features. We then apply the same projector $P$ to obtain the fine-grained visual tokens:
\begin{equation}
 V_f=P(F_r)\in\mathbb{R}^{N_f\times d},\quad N_f=H_fW_f=r^2\times N_c.
\end{equation}
With this construction, each coarse-grained visual token corresponds to $r^2$ fine-grained visual tokens. It is worth noting that we reuse the pretrained visual projector $P$ to map the fine-grained visual features into the semantic space of the LLM. This enables these features to participate in the subsequent image--language interaction without requiring an additional adapter.

\subsection{Visual Token Routing}
\label{sec:visual_token_routing}

In prior MLLM-based segmentation methods, the LLM receives spatially compressed visual features and a text query, and then directly generates special segmentation tokens or structured sequences. However, spatial compression may obscure local details, making it difficult for the LLM to segment complex objects accurately. To alleviate this issue, we introduce a special token \texttt{<UNFOLD>}, along with a lightweight router that enables the LLM to adaptively select the required fine-grained visual tokens for generating segmentation tokens.

Specifically, the LLM generates the \texttt{<UNFOLD>} token after processing the coarse-grained tokens $V_c$ and the text query $T$. We denote the final-layer hidden states at the coarse-grained visual positions as $H_c=[h_1,\ldots,h_{N_c}]^\top\in\mathbb{R}^{N_c\times d}$, and the hidden state corresponding to \texttt{<UNFOLD>} as $h_u\in\mathbb{R}^{d}$. We introduce two MLPs, $\operatorname{MLP}_q$ and $\operatorname{MLP}_k$, to project the normalized hidden states into query and key representations, respectively. The router then computes an unfolding score for each position:
\begin{equation}
        q= \operatorname{MLP}_q\!\left(\operatorname{LN}_q(h_u)\right),\quad
        k_i= \operatorname{MLP}_k\!\left(\operatorname{LN}_k(h_i)\right),\quad
        p_i= \sigma\!\left(\frac{q^\top k_i}{\sqrt{d}}\right),
\end{equation}
where $\operatorname{LN}$ denotes layer normalization, and $\sigma$ represents the sigmoid function. We adopt threshold filtering to select highly relevant candidate tokens. To control the number of additional visual tokens, we further apply top-$K$ selection on the filtered visual tokens and obtain the set of position indices $\mathcal{S}$ for the coarse-grained visual tokens selected for unfolding:
\begin{equation}
    \mathcal{S}
    =
    \left\{
        i\in\operatorname{TopK}\!\left(\{p_j\}_{j=1}^{N_c},K\right)
        \;\middle|\;
        p_i\geq\tau
    \right\}.
\end{equation}
where $K$ represents the maximum number of visual tokens selected for unfolding, and $\tau$ denotes the filtering threshold. The router then retrieves the fine-grained visual tokens corresponding to $\mathcal{S}$ and incorporates them into subsequent segmentation representation generation.

\subsection{Visual Token Unfolding and Mask Prediction}
\label{sec:visual_token_unfolding}

Unlike prior methods, we insert the fine-grained visual tokens corresponding to $\mathcal{S}$ before generating the special segmentation token \texttt{<SEG>}. This enables the LLM to incorporate both global context and local details. Specifically, given the set of position indices $\mathcal{S}$, we exploit the spatial correspondence between the coarse- and fine-grained visual features to extract the corresponding visual tokens from $V_f$. Let $\Omega(i)$ denote the $r\times r$ fine-grained spatial locations associated with the $i$-th coarse-grained location, and let $v_j^f$ represent the $j$-th token in $V_f$. The sequence of unfolded visual tokens is concatenated as follows:
\begin{equation}
    V_{\mathrm{unfold}}
    = \operatorname{Concat}_{i\in\mathcal{S}}
    \left([v_j^f]_{j\in\Omega(i)}\right)
    \in\mathbb{R}^{L_{\mathrm{unfold}}\times d},\quad
    L_{\mathrm{unfold}}=r^2|\mathcal{S}|\leq r^2K,
\end{equation}
The selected coarse-grained tokens are sorted in descending order based on their unfolding scores, while the fine-grained tokens corresponding to each coarse-grained token are arranged in a row-major spatial order. Subsequently, we insert $V_{\mathrm{unfold}}$ after the \texttt{<UNFOLD>} token. The whole sequence can be formalized as follows (other identifiers in the conversation template are omitted for brevity):
\begin{equation}
    \left[
        V_c,\ T,\ \texttt{<UNFOLD>},\
        V_{\mathrm{unfold}},\ \texttt{<SEG>}
    \right],
\end{equation}
The LLM processes the sequence to generate the \texttt{<SEG>} token for mask prediction. We denote the hidden feature of this token as $h_{\mathrm{seg}}\in\mathbb{R}^d$. Next, we rearrange the fine-grained visual features $V_f$ into a spatial grid format and compute the mask logits $M$ via a scaled dot product with $h_{\mathrm{seg}}$. Finally, we upsample $M$ to the original image resolution to obtain the pixel-level mask:
\begin{equation}
    M=\operatorname{Reshape}\left(\frac{h_{\mathrm{seg}}V_f^T}{\sqrt{d}}\right)
    \in\mathbb{R}^{H_f\times W_f}.
\end{equation}

\subsection{Training Objectives}
\label{sec:training_objectives}
\textbf{Router Supervision.}
Our goal is to guide the router toward visual tokens that benefit segmentation. We observe that the limited spatial resolution of coarse-grained features often hinders precise segmentation in mixed-region with foreground and background. We therefore design a mixed-region supervision method that directs the router toward these regions. As illustrated in \Figure~\ref{fig:router_labels}, we partition the ground-truth mask $M_{\mathrm{gt}}$ according to the spatial resolution of the coarse-grained feature map and compute the foreground occupancy of each cell through average pooling, yielding an occupancy map $A_{\mathrm{gt}}$. Locations satisfying $0.1<A_{\mathrm{gt}}(i)<0.9$ contain substantial proportions of both foreground and background, making them difficult to capture precisely with a single coarse-grained representation. We label these locations positive and all remaining locations negative. However, applying this\begin{wrapfigure}{r}{0.47\textwidth}
  \centering
  \includegraphics[width=\linewidth]{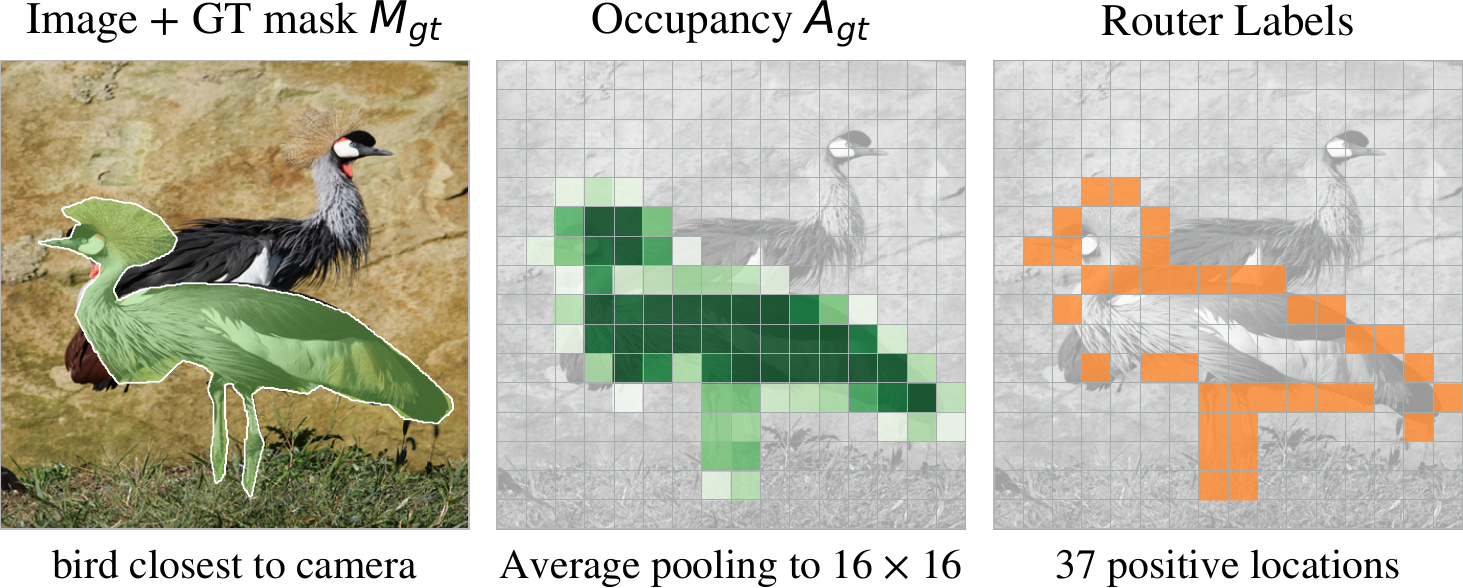}
  \caption{Construction of router labels.}
  \label{fig:router_labels}
\end{wrapfigure}supervision to every sample may encourage unnecessary unfolding for simple targets that can already be segmented accurately using coarse-grained features. To address this, we propose a simple-sample skipping strategy, which upsamples occupancy map $A_{\mathrm{gt}}$ to the original resolution to obtain a reconstructed mask $\widetilde{M}_{\mathrm{gt}}$ and compute its IoU score with the ground-truth mask. If $\operatorname{IoU}(\widetilde{M}_{\mathrm{gt}},M_{\mathrm{gt}})>\tau_{\mathrm{simple}}$, all locations in the sample are labeled negative to discourage unnecessary unfolding. The router is trained using weighted binary cross-entropy loss $\mathcal{L}_{\mathrm{router}}$ to mitigate class imbalance. The complete router label construction procedure is provided in \Appendix~\ref{app:router_label_construction}.

We jointly optimize text generation, mask prediction, and router token selection. The autoregressive text generation loss $\mathcal{L}_{\mathrm{text}}$ is computed using cross-entropy over text tokens and special tokens, excluding the inserted fine-grained visual tokens. The mask loss $\mathcal{L}_{\mathrm{mask}}$ combines binary cross-entropy (BCE) and Dice losses to enforce consistency between predicted and ground-truth masks. The overall training objective is $\mathcal{L_{\mathrm{total}}}=\mathcal{L}_{\mathrm{text}}+\mathcal{L}_{\mathrm{mask}}+\mathcal{L}_{\mathrm{router}}$.

\section{Experiment}
\subsection{Experimental Setup}
\textbf{Implementation Details.}
We build {\bf \textit{VTU}} upon the 2B and 8B variants of InternVL3~\citep{internvl3}, initialized from their corresponding official pretrained weights, while the router is randomly initialized. We set the top-$K$ selection to $K=8$, the filtering threshold to $\tau=0.5$, and the simple-sample threshold to $\tau_{\mathrm{simple}}=0.9$. InternVL3 uses a spatial downsampling factor of $r=2$, so each selected coarse-grained token corresponds to $2\times2$ fine-grained tokens. We fine-tune the visual encoder and LLM using LoRA~\citep{lora} and jointly train the newly introduced router. The LoRA ranks are set to 128 and 64 for the 2B and 8B models, respectively. We use AdamW~\citep{adamw} with a cosine learning rate schedule, setting the initial learning rates to $1\mathrm{e}{-4}$ and $6\mathrm{e}{-5}$ for the 2B and 8B models, respectively. Both models are trained for one epoch on eight NVIDIA RTX 4090 GPUs with BF16 mixed precision, gradient checkpointing, and gradient accumulation, yielding a global batch size of 128 for each model. More training details are provided in \Appendix~\ref{app:training_details}.

\textbf{Training Datasets and Baselines.}
We conduct joint training and evaluation on multiple datasets, including {\bf RefCOCO}~\citep{refcoco/refcoco+}, {\bf RefCOCO+}~\citep{refcoco/refcoco+}, {\bf RefCOCOg}~\citep{refcocog}, and {\bf RefCLEF}~\citep{refclef} for referring expression segmentation, {\bf gRefCOCO}~\citep{grefcoco} for generalized referring expression segmentation, {\bf ReasonSeg}~\citep{lisa} for reasoning segmentation, and {\bf ADE20K}~\citep{ade20k}, {\bf COCOStuff}~\citep{cocostuff}, {\bf PASCAL Context (PC-59)}~\citep{context59}, and {\bf PASCAL VOC (PAS-20)}~\citep{pascal} for semantic segmentation. We additionally incorporate several VQA datasets to preserve the model's visual understanding capabilities. Given the substantial differences in dataset scales, we adjust their sampling proportions to balance contributions during training. For evaluation, we compare our method with representative MLLM-based segmentation methods under the \textit{sequence-as-mask} and \textit{embedding-as-mask} paradigms. More datasets and baseline settings are provided in \Appendix~\ref{app:datasets_and_baselines}.

\subsection{Comparison with State-of-the-Arts}

\textbf{Referring Expression Segmentation.}
We conduct experiments on three classic referring segmentation benchmarks. \Table~\ref{tab:res} presents the evaluation results of {\bf \textit{VTU}} on RefCOCO, RefCOCO+, and RefCOCOg. Compared with other representative methods, {\bf \textit{VTU-8B}} achieves the best results across all evaluation splits, with an average cIoU of 85.6\%. Notably, the smaller {\bf \textit{VTU-2B}} also achieves an average cIoU of 83.2\%, outperforming all compared methods, including ALToLLM-8B and SELF1E-SEG-8B, which adopt larger MLLMs. Crucially, our method does not rely on any external mask decoder yet outperforms decoder-based methods in average cIoU. These results highlight the value of our method in improving segmentation performance by selectively incorporating local fine-grained visual information before generating the segmentation token.

\textbf{Generalized Referring Expression Segmentation.}
We evaluate {\bf \textit{VTU}} on gRefCOCO, which includes expressions referring to multiple or absent targets, to validate its performance in more general referring scenarios. As shown in \Table~\ref{tab:gres}, we conduct comparisons under both zero-shot and dataset-specific fine-tuning settings. In the zero-shot setting, {\bf \textit{VTU-8B}} achieves the best cIoU and gIoU across three splits, with an average score of 55.6\%, surpassing the prior \textit{SOTA} PSALM-1.3B by 6.4\%. Moreover, {\bf \textit{VTU-2B}} also achieves competitive performance. For the fine-tuning setting, two {\bf \textit{VTU}} variants achieve average scores of 76.4\% and 78.6\%, respectively, both surpassing prior methods. This demonstrates that our method remains effective in both multiple or absent target scenarios.

\begin{table*}[t]
\centering
\tiny
\setlength{\tabcolsep}{3pt}
\caption{Referring expression segmentation results in cIoU (\%). \textbf{\textit{Avg.}} is the mean cIoU over eight evaluation splits. Best results are shown in \textbf{bold}. ``(ft)'' denotes fine-tuning on the training split of the corresponding dataset. Mask Decoder indicates the use of an external decoder.}
\label{tab:res}
\edef\VTUoriginalrulewidth{\the\arrayrulewidth}

\setlength{\arrayrulewidth}{0.4pt}
\begin{tabular}{
    >{\raggedright\arraybackslash}p{\dimexpr .26\linewidth-2\tabcolsep\relax}!{\vrule width 0.4pt}
    >{\centering\arraybackslash}p{\dimexpr .18\linewidth-2\tabcolsep\relax}
    >{\centering\arraybackslash}p{\dimexpr .08\linewidth-2\tabcolsep\relax}!{\vrule width 0.4pt}
    *{3}{>{\centering\arraybackslash}p{\dimexpr (.48\linewidth-4pt)/9-2\tabcolsep\relax}}:
    *{3}{>{\centering\arraybackslash}p{\dimexpr (.48\linewidth-4pt)/9-2\tabcolsep\relax}}:
    *{2}{>{\centering\arraybackslash}p{\dimexpr (.48\linewidth-4pt)/9-2\tabcolsep\relax}}!{\vrule width 0.4pt}
    >{\centering\arraybackslash}p{\dimexpr (.48\linewidth-4pt)/9-2\tabcolsep\relax}
}
\noalign{\hrule height 0.6pt}

\rowcolor{headergray}
 & & \textbf{Mask} &
\multicolumn{3}{c:}{\textbf{RefCOCO}} &
\multicolumn{3}{c:}{\textbf{RefCOCO+}} &
\multicolumn{2}{c!{\vrule width 0.8pt}}{\textbf{RefCOCOg}} & \\

\rowcolor{headergray}
\multirow{-2}{*}{\textbf{Methods}} &
\multirow{-2}{*}{\textbf{MLLM}} &
\textbf{Decoder} &
val & testA & testB & val & testA & testB & val & test &
\multirow{-2}{*}{\textbf{\textit{Avg.}}} \\
\noalign{\global\arrayrulewidth=0.4pt}
\hline\hline

\rowcolor{bodygray}
\multicolumn{12}{l}{\bf \textit{Paradigm: sequence-as-mask}} \\

\rowcolor{white}
VistaLLM-13B \pub{(CVPR'24)}
& EVA-CLIP+Vicuna-13B & \no
& 77.2 & 78.7 & 73.9 & 71.8 & 74.4 & 65.6 & 69.8 & 71.9
& 72.9 \\

\rowcolor{bodygray}
Text4Seg-13B \pub{(ICLR'25)}
& LLaVA1.5-13B & \no
& 71.3 & 72.9 & 70.3 & 65.9 & 70.0 & 61.8 & 66.8 & 67.6
& 68.3 \\

\rowcolor{white}
Text4Seg-13B \pub{(ICLR'25)}
& LLaVA1.5-13B & \yes
& 80.2 & 82.7 & 77.3 & 73.7 & 78.6 & 67.6 & 74.0 & 75.1
& 76.2 \\

\rowcolor{bodygray}
Text4Seg-8B \pub{(ICLR'25)}
& InternVL2-8B & \no
& 70.3 & 71.9 & 68.7 & 65.0 & 68.9 & 60.8 & 66.7 & 67.6
& 67.5 \\

\rowcolor{white}
Text4Seg-8B \pub{(ICLR'25)}
& InternVL2-8B & \yes
& 79.2 & 81.7 & 75.6 & 72.8 & 77.9 & 66.5 & 74.0 & 75.3
& 75.4 \\

\rowcolor{bodygray}
HiMTok-8B (ft) \pub{(ICCV'25)}
& InternVL2.5-8B & \yes
& 85.9 & 86.3 & 83.9 & 80.5 & 83.7 & 76.4 & 80.1 & 80.9
& 82.2 \\

\rowcolor{white}
ALToLLM-8B \pub{(NeurIPS'25)}
& InternVL2.5-8B & \yes
& 85.8 & 86.6 & 84.7 & 81.3 & 83.8 & 77.0 & 80.6 & 81.4
& 82.7 \\

\rowcolor{bodygray}
STAMP-7B \pub{(CVPR'26)}
& Qwen2VL-7B & \no
& 78.1 & 79.2 & 76.8 & 74.7 & 77.6 & 70.9 & 75.7 & 76.2
& 76.2 \\

\rowcolor{white}
STAMP-7B \pub{(CVPR'26)}
& Qwen2VL-7B & \yes
& 83.1 & 84.5 & 80.8 & 79.4 & 82.8 & 74.6 & 79.9 & 80.4
& 80.7 \\
\noalign{\global\arrayrulewidth=0.4pt}
\hline
\rowcolor{bodygray}
\multicolumn{12}{l}{\bf \textit{Paradigm: embedding-as-mask}} \\

\rowcolor{white}
LISA-7B (ft) \pub{(CVPR'24)}
& LLaVA1.1-7B & \yes
& 74.9 & 79.1 & 72.3 & 65.1 & 70.8 & 58.1 & 67.9 & 70.6
& 69.9 \\

\rowcolor{bodygray}
PixelLM-7B \pub{(CVPR'24)}
& LLaVA-7B & \yes
& 73.0 & 76.5 & 68.2 & 66.3 & 71.7 & 58.3 & 69.3 & 70.5
& 69.2 \\

\rowcolor{white}
LaSagnA-7B \pub{(arXiv'24)}
& LLaVA-7B & \yes
& 76.8 & 78.7 & 73.8 & 66.4 & 70.6 & 60.1 & 70.6 & 71.9
& 71.1 \\

\rowcolor{bodygray}
GSVA-13B (ft) \pub{(CVPR'24)}
& LLaVA-13B & \yes
& 79.2 & 81.7 & 77.1 & 70.3 & 73.8 & 63.9 & 75.7 & 77.0
& 74.8 \\

\rowcolor{white}
u-LLaVA-7B \pub{(ECAI'24)}
& CLIP+Vicuna1.1-7B & \yes
& 83.0 & 85.1 & 80.5 & 77.1 & 81.7 & 70.6 & 77.1 & 78.0
& 79.1 \\

\rowcolor{bodygray}
GLaMM-7B \pub{(CVPR'24)}
& CLIP+Vicuna-7B & \yes
& 79.5 & 83.2 & 76.9 & 72.6 & 78.7 & 64.6 & 74.2 & 74.9
& 75.6 \\

\rowcolor{white}
VisionLLM v2-7B \pub{(NeurIPS'24)}
& CLIP+Vicuna-7B & \yes
& 76.6 & 79.3 & 74.3 & 64.5 & 69.8 & 61.5 & 70.7 & 71.2
& 71.0 \\

\rowcolor{bodygray}
PSALM-1.3B \pub{(ECCV'24)}
& Swin-B+Phi1.5-1.3B & \yes
& 83.6 & 84.7 & 81.6 & 72.9 & 75.5 & 70.1 & 73.8 & 74.4
& 77.1 \\

\rowcolor{white}
OMG-LLaVA-7B (ft) \pub{(NeurIPS'24)}
& OMG-Seg+InternLM2-7B & \yes
& 78.0 & 80.3 & 74.1 & 69.1 & 73.1 & 63.0 & 72.9 & 72.9
& 72.9 \\

\rowcolor{bodygray}
HyperSeg-3B \pub{(CVPR'25)}
& Mipha-3B & \yes
& 84.8 & 85.7 & 83.4 & 79.0 & 83.5 & 75.2 & 79.4 & 78.9
& 81.2 \\

\rowcolor{white}
UFO-8B (ft) \pub{(NeurIPS'25)}
& InternVL2.5-8B & \no
& 81.0 & 82.6 & 78.6 & 77.1 & 80.4 & 72.6 & 76.7 & 77.3
& 78.3 \\

\rowcolor{bodygray}
SELF1E-2B \pub{(CVPR'26)}
& InternVL3-2B & \no
& 80.2 & 82.1 & 77.6 & 74.6 & 79.1 & 69.2 & 77.0 & 77.8
& 77.2 \\

\rowcolor{white}
SELF1E-SEG-2B \pub{(CVPR'26)}
& InternVL3-2B & \no
& 84.3 & 85.4 & 82.3 & 78.9 & 83.5 & 75.1 & 80.4 & 81.0
& 81.4 \\

\rowcolor{bodygray}
SELF1E-8B \pub{(CVPR'26)}
& InternVL3-8B & \no
& 82.5 & 83.8 & 80.1 & 77.6 & 81.6 & 73.7 & 79.1 & 79.8
& 79.8 \\

\rowcolor{white}
SELF1E-SEG-8B \pub{(CVPR'26)}
& InternVL3-8B & \no
& 84.7 & 86.2 & 83.4 & 80.2 & 84.2 & 77.0 & 82.1 & 82.8
& 82.6 \\

\noalign{\global\arrayrulewidth=0.4pt}
\arrayrulecolor{oursbg!85!black}
\hdashline
\arrayrulecolor{black}
\noalign{\global\arrayrulewidth=\VTUoriginalrulewidth\relax}

\rowcolor{oursbg}
\textbf{\textit{VTU-2B}}
& InternVL3-2B & \no
& 85.0
& 86.8
& 84.0
& 81.3
& 84.7
& 78.2
& 82.8
& 82.9
& 83.2
\\

\rowcolor{oursbg}
\textbf{\textit{VTU-8B}}
& InternVL3-8B & \no
& \textbf{87.3}
& \textbf{88.2}
& \textbf{86.5}
& \textbf{83.8}
& \textbf{87.0}
& \textbf{81.8}
& \textbf{84.9}
& \textbf{84.9}
& \textbf{85.6}
\\

\noalign{\hrule height 0.6pt}
\end{tabular}
\end{table*}

\textbf{Reasoning Segmentation.}
Reasoning Segmentation is a benchmark introduced by LISA~\citep{lisa} for reasoning-based segmentation, which requires models to understand complex or implicit language instructions in the context of an image and infer the intended targets. We conduct experiments on ReasonSeg. As shown in \Table~\ref{tab:reasonseg}, {\bf \textit{VTU-8B}} achieves the best performance on both the validation and test sets, reaching cIoU / gIoU scores of 73.0\% / 70.5\% and 71.0\% / 69.5\%, respectively. The smaller {\bf \textit{VTU-2B}} also exhibits competitive potential. Compared with SELF1E-8B, the two metrics differ by only approximately 2\%. Notably, our method achieves the best performance without explicitly employing chain-of-thought (CoT)~\citep{cot} techniques. These results demonstrate that our method preserves the model's strong reasoning capabilities while enabling segmentation.

\textbf{Open-Vocabulary Semantic Segmentation.}
We evaluate our {\bf \textit{VTU}} on open-vocabulary semantic segmentation. Following common practice, we train on COCOStuff and evaluate on ADE20K (A-150), PASCAL Context (PC-59), and PASCAL VOC (PAS-20), using mIoU as the evaluation metric. To obtain a multi-class segmentation map, we perform inference independently for each category to produce a logits map and assign each pixel to the category with the highest score. As shown in \Table~\ref{tab:ovss}, our method achieves promising performance with an average mIoU of 53.0\% and 57.3\%, which is only lower than HyperSeg-3B equipped with an additional mask decoder. Our method achieves the best result on A-150 and remains competitive on PC-59 and PAS-20. Notably, some methods are fine-tuned using the evaluation datasets. For a fair comparison, we follow the training setting of SELF1E and further fine-tune our method on these training sets. The results show that {\bf \textit{VTU-2B}} and {\bf \textit{VTU-8B}} achieve average mIoU scores of 77.6\% and 79.2\%, respectively, surpassing HiMTok-8B$^*$ and SELF1E-2B$^*$. These results show that the substantial potential of our method for open-vocabulary semantic segmentation.

\textbf{General Visual Understanding.}
We further evaluate {\bf \textit{VTU}} on eight visual understanding benchmarks to validate whether it retains general visual understanding capabilities. As shown in \Table~\ref{tab:vqa}, {\bf \textit{VTU}} achieves competitive performance while attaining strong segmentation capabilities. Our {\bf \textit{VTU}} outperforms SELF1E of the same model scale across all eight benchmarks and matches or exceeds InternVL3 on GQA and POPE benchmarks. These results demonstrate that our method enhances segmentation performance without compromising the model's generalization capabilities. We have provided more analysis on the general visual capabilities of the model in the Appendix~\ref{app:vqa}.

\begin{table}[t]
\centering
\tiny
\setlength{\tabcolsep}{3pt}
\edef\VTUoriginalrulewidth{\the\arrayrulewidth}
\caption{Results for generalized referring segmentation on gRefCOCO. We compare results under both zero-shot and dataset-specific fine-tuning settings.}
\label{tab:gres}
\setlength{\arrayrulewidth}{0.4pt}
\begin{tabular}{
    >{\raggedright\arraybackslash}p{\dimexpr .26\linewidth-2\tabcolsep\relax}!{\vrule width 0.4pt}
    >{\centering\arraybackslash}p{\dimexpr .22\linewidth-2\tabcolsep\relax}
    >{\centering\arraybackslash}p{\dimexpr .08\linewidth-2\tabcolsep\relax}!{\vrule width 0.4pt}
    *{2}{>{\centering\arraybackslash}p{\dimexpr (.44\linewidth-2pt)/7-2\tabcolsep\relax}}:
    *{2}{>{\centering\arraybackslash}p{\dimexpr (.44\linewidth-2pt)/7-2\tabcolsep\relax}}:
    *{2}{>{\centering\arraybackslash}p{\dimexpr (.44\linewidth-2pt)/7-2\tabcolsep\relax}}!{\vrule width 0.4pt}
    >{\centering\arraybackslash}p{\dimexpr (.44\linewidth-2pt)/7-2\tabcolsep\relax}
}
\noalign{\hrule height 0.6pt}
\rowcolor{headergray}
 & & \textbf{Mask} &
\multicolumn{2}{c:}{\textbf{val}} &
\multicolumn{2}{c:}{\textbf{testA}} &
\multicolumn{2}{c!{\vrule width 0.4pt}}{\textbf{testB}} & \\
\rowcolor{headergray}
\multirow{-2}{*}{\textbf{Methods}} &
\multirow{-2}{*}{\textbf{MLLM}} &
\textbf{Decoder} &
cIoU & gIoU & cIoU & gIoU & cIoU & gIoU &
\multirow{-2}{*}{\textbf{\textit{Avg.}}} \\
\noalign{\global\arrayrulewidth=0.4pt}
\hline\hline
\rowcolor{bodygray}
\multicolumn{10}{l}{\bf \textit{Zero-Shot}} \\
\rowcolor{white}
LaSagnA-7B \pub{(arXiv'24)} & LLaVA-7B & \yes & 38.1 & 32.4 & 50.4 & 47.3 & 42.1 & 38.9 & 41.5 \\
\rowcolor{bodygray}
PSALM-1.3B \pub{(ECCV'24)} & Swin-B+Phi1.5-1.3B & \yes & 42.0 & 43.3 & 52.4 & 54.5 & 50.6 & 52.5 & 49.2 \\
\rowcolor{white}
OMG-LLaVA-7B \pub{(NeurIPS'24)} & OMG-Seg+InternLM2-7B & \yes & 39.3 & 36.1 & 52.4 & 50.1 & 43.7 & 42.2 & 44.0 \\
\rowcolor{bodygray}
LIRA-8B \pub{(ICCV'25)} & InternVL2-8B & \yes & 40.9 & 36.7 & 52.4 & 50.4 & 44.9 & 42.4 & 44.6 \\
\rowcolor{white}
SELF1E-2B \pub{(CVPR'26)} & InternVL3-2B & \no & 41.4 & 35.2 & 55.6 & 51.4 & 47.0 & 42.7 & 45.6 \\
\rowcolor{bodygray}
SELF1E-8B \pub{(CVPR'26)} & InternVL3-8B & \no & 44.4 & 37.5 & 57.5 & 53.2 & 50.9 & 45.6 & 48.2 \\
\noalign{\global\arrayrulewidth=0.4pt}
\arrayrulecolor{oursbg!85!black}
\hdashline
\arrayrulecolor{black}
\noalign{\global\arrayrulewidth=\VTUoriginalrulewidth\relax}
\rowcolor{oursbg}
\textbf{\textit{VTU-2B}} & InternVL3-2B & \no & 45.3 & 40.3 & 51.1 & 54.3 & 48.5 & 51.9 & 48.6 \\
\rowcolor{oursbg}
\textbf{\textit{VTU-8B}} & InternVL3-8B & \no & \textbf{50.9} & \textbf{45.9} & \textbf{60.8} & \textbf{61.6} & \textbf{56.5} & \textbf{57.9} & \textbf{55.6} \\
\noalign{\global\arrayrulewidth=0.4pt}
\hline
\rowcolor{bodygray}
\multicolumn{10}{l}{\bf \textit{Fine-tuned on gRefCOCO}} \\
\rowcolor{white}
LISA-13B (ft) \pub{(CVPR'24)} & LLaVA-13B & \yes & 64.0 & 65.2 & 71.0 & 70.0 & 62.3 & 62.1 & 65.8 \\
\rowcolor{bodygray}
GSVA-13B \pub{(CVPR'24)} & LLaVA-13B & \yes & 66.4 & 70.0 & 72.8 & 73.3 & 63.2 & 65.5 & 68.5 \\
\rowcolor{white}
SAM4MLLM-8B \pub{(ECCV'24)} & LLaVA1.6-8B & \yes & 67.8 & 71.9 & 72.2 & 74.2 & 63.4 & 65.3 & 69.1 \\
\rowcolor{bodygray}
Text4Seg-8B \pub{(ICLR'25)} & InternVL2-8B & \yes & 69.1 & 74.4 & 73.8 & 75.1 & 66.6 & 67.3 & 71.1 \\
\rowcolor{white}
Text4Seg-13B \pub{(ICLR'25)} & LLaVA1.5-13B & \yes & 69.8 & 74.8 & 74.3 & 75.1 & 67.1 & 68.0 & 71.5 \\
\rowcolor{bodygray}
HiMTok-8B (ft) \pub{(ICCV'25)} & InternVL2.5-8B & \yes & 70.4 & 72.1 & 74.9 & 73.5 & 72.0 & 71.7 & 72.4 \\
\rowcolor{white}
STAMP-7B \pub{(CVPR'26)} & Qwen2VL-7B & \no & 70.9 & 74.4 & 74.7 & 73.8 & 69.1 & 68.1 & 71.8 \\
\rowcolor{bodygray}
STAMP-7B \pub{(CVPR'26)} & Qwen2VL-7B & \yes & 73.6 & \textbf{77.6} & 77.2 & 77.6 & 71.6 & 71.4 & 74.8 \\
\noalign{\global\arrayrulewidth=0.4pt}
\arrayrulecolor{oursbg!85!black}
\hdashline
\arrayrulecolor{black}
\noalign{\global\arrayrulewidth=\VTUoriginalrulewidth\relax}
\rowcolor{oursbg}
\textbf{\textit{VTU-2B}} & InternVL3-2B & \no & 79.5 & 72.8 & 79.3 & 79.0 & 74.0 & 73.6 & 76.4 \\
\rowcolor{oursbg}
\textbf{\textit{VTU-8B}} & InternVL3-8B & \no & \textbf{81.2} & 75.3 & \textbf{81.7} & \textbf{81.1} & \textbf{76.7} & \textbf{75.8} & \textbf{78.6} \\
\noalign{\hrule height 0.6pt}
\end{tabular}
\end{table}

\begin{table}[t]
\centering
\tiny
\ifdefined\VTUtablewidthbox\else\newsavebox{\VTUtablewidthbox}\fi
\long\def\VTUfilltable#1{%
  \sbox{\VTUtablewidthbox}{\setlength{\tabcolsep}{0pt}#1}%
  \setlength{\tabcolsep}{\dimexpr(\linewidth-\wd\VTUtablewidthbox)/14\relax}%
  \ifdim\tabcolsep<0pt
    \PackageWarning{VTUtables}{Natural table width exceeds its minipage}%
    \setlength{\tabcolsep}{0pt}%
  \fi
  #1%
}
\edef\VTUoriginalrulewidth{\the\arrayrulewidth}
\setlength{\arrayrulewidth}{0.4pt}

\begin{minipage}[t]{0.49\linewidth}
\centering
\caption{Results for reasoning segmentation on the ReasonSeg validation and test sets. We report cIoU and gIoU (\%).}
\label{tab:reasonseg}
\VTUfilltable{%
\begin{tabular}{l!{\vrule width 0.4pt}cc!{\vrule width 0.4pt}cc:cc}
\noalign{\hrule height 0.6pt}
\rowcolor{headergray}
 & & \textbf{Mask} & \multicolumn{2}{c:}{\textbf{val}} & \multicolumn{2}{c}{\textbf{test}} \\
\rowcolor{headergray}
\multirow{-2}{*}{\textbf{Methods}} & \multirow{-2}{*}{\textbf{MLLM}} & \textbf{Decoder} & cIoU & gIoU & cIoU & gIoU \\
\hline\hline
\rowcolor{white}
LISA-7B (ft) & LLaVA1.5-7B & \yes & 62.9 & 61.3 & 56.9 & 55.6 \\
\rowcolor{bodygray}
LISA-13B (ft) & LLaVA1.5-13B & \yes & 72.9 & 65.0 & 62.2 & 61.3 \\
\rowcolor{white}
SAM4MLLM-8B & LLaVA1.6-8B & \yes & 60.4 & 58.4 & - & - \\
\rowcolor{bodygray}
READ-7B & LLaVA1.5-7B & \yes & 67.6 & 59.8 & 58.6 & 58.5 \\
\rowcolor{white}
HiMTok-8B & InternVL2.5-8B & \yes & 67.0 & 60.7 & 66.2 & 60.8 \\
\rowcolor{bodygray}
ALToLLM-8B & InternVL2.5-8B & \yes & 67.3 & 62.8 & - & - \\
\rowcolor{white}
STAMP-2B & Qwen2VL-2B & \no & 63.9 & 65.1 & 60.9 & 62.7 \\
\rowcolor{bodygray}
SELF1E-2B & InternVL3-2B & \no & 68.8 & 59.4 & 57.6 & 57.3 \\
\rowcolor{white}
SELF1E-8B & InternVL3-8B & \no & 69.7 & 65.9 & 67.0 & 65.7 \\
\noalign{\global\arrayrulewidth=0.4pt}
\arrayrulecolor{oursbg!85!black}
\hdashline
\arrayrulecolor{black}
\noalign{\global\arrayrulewidth=\VTUoriginalrulewidth\relax}
\rowcolor{oursbg}
\textbf{\textit{VTU-2B}} & InternVL3-2B & \no & 70.2 & 64.2 & 65.9 & 64.6 \\
\rowcolor{oursbg}
\textbf{\textit{VTU-8B}} & InternVL3-8B & \no & \bf 73.0 & \textbf{70.5} & \textbf{71.0} & \textbf{69.5} \\[0.8pt]
\noalign{\hrule height 0.6pt}
\end{tabular}%
}
\end{minipage}\hfill
\begin{minipage}[t]{0.49\linewidth}
\centering
\caption{Result for open-vocabulary semantic segmentation in mIoU (\%). $^{*}$ denotes fine-tuning on the corresponding dataset.}
\label{tab:ovss}
\VTUfilltable{%
\begin{tabular}{l!{\vrule width 0.4pt}cc!{\vrule width 0.4pt}ccc!{\vrule width 0.4pt}c}
\noalign{\hrule height 0.6pt}
\rowcolor{headergray}
 & & \textbf{Mask} & & & & \\
\rowcolor{headergray}
\multirow{-2}{*}{\textbf{Methods}} & \multirow{-2}{*}{\textbf{MLLM}} & \textbf{Decoder} & \multirow{-2}{*}{\textbf{A-150}} & \multirow{-2}{*}{\textbf{PC-59}} & \multirow{-2}{*}{\textbf{PAS-20}} & \multirow{-2}{*}{\textbf{\textit{Avg.}}} \\
\hline\hline
\rowcolor{white}
PSALM-1.3B & Swin-B+Phi1.5-1.3B & \yes & 18.2 & 48.5 & 81.3 & 49.3 \\
\rowcolor{bodygray}
LaSagnA-7B & LLaVA-7B & \yes & 14.3 & 46.1 & 69.8 & 43.4 \\
\rowcolor{white}
HyperSeg-3B & Mipha-3B & \yes & 22.3 & 64.6 & \bf 92.1 & \bf 59.7 \\
\rowcolor{bodygray}
Text4Seg-7B & LLaVA1.5-7B & \no & 16.5 & 52.5 & 76.5 & 48.5 \\
\rowcolor{white}
SELF1E-2B & InternVL3-2B & \no & 24.0 & 36.9 & 44.8 & 35.2 \\
\noalign{\global\arrayrulewidth=0.4pt}
\arrayrulecolor{oursbg!85!black}
\hdashline
\arrayrulecolor{black}
\noalign{\global\arrayrulewidth=\VTUoriginalrulewidth\relax}
\rowcolor{oursbg}
\textbf{\textit{VTU-2B}} & InternVL3-2B & \no & 27.4 & 59.0 & 72.6 & 53.0 \\
\rowcolor{oursbg}
\textbf{\textit{VTU-8B}} & InternVL3-8B & \no & \bf 29.5 & \bf 65.4 & 77.1 & 57.3 \\
\hline
\rowcolor{white}
HiMTok-8B$^*$ & InternVL2.5-8B & \yes & 25.0 & 43.9 & 82.0 & 50.3 \\
\rowcolor{bodygray}
SELF1E-2B$^*$ & InternVL3-2B & \no & 50.2 & 64.6 & 89.9 & 68.2 \\
\noalign{\global\arrayrulewidth=0.4pt}
\arrayrulecolor{oursbg!85!black}
\hdashline
\arrayrulecolor{black}
\noalign{\global\arrayrulewidth=\VTUoriginalrulewidth\relax}
\rowcolor{oursbg}
\textbf{\textit{VTU-2B$^*$}} & InternVL3-2B & \no & 59.4 & 77.8 & 95.5 & 77.6 \\
\rowcolor{oursbg}
\textbf{\textit{VTU-8B$^*$}} & InternVL3-8B & \no & \textbf{63.0} & \textbf{78.3} & \textbf{96.3} & \textbf{79.2} \\
\noalign{\hrule height 0.6pt}
\end{tabular}%
}
\end{minipage}
\end{table}

\subsection{Ablation Study}
In this section, we conduct ablation studies on the core designs of {\bf \textit{VTU}}. We compare the impacts of different token selection and router supervision strategies on segmentation performance, and analyze which visual regions can provide valid visual evidence. We then demonstrate that superior performance can be attained by introducing only a small number of effective visual tokens. All ablation experiments are performed based on {\bf \textit{VTU-2B}}, with SELF1E-SEG-2B serving as the baseline.

\begin{table}[t]
\centering
\tiny
\setlength{\tabcolsep}{3pt}
\edef\VTUoriginalrulewidth{\the\arrayrulewidth}
\caption{Comparison of general visual understanding performance.}
\label{tab:vqa}
\setlength{\arrayrulewidth}{0.4pt}
\begin{tabular}{>{\raggedright\arraybackslash}p{\dimexpr .2\linewidth-2\tabcolsep\relax}!{\vrule width 0.4pt}*{8}{>{\centering\arraybackslash}p{\dimexpr (.8\linewidth-0.4pt)/8-2\tabcolsep\relax}}}
\noalign{\hrule height 0.6pt}
\rowcolor{headergray}
\textbf{Methods} & \textbf{VQAv2} & \textbf{OKVQA} & \textbf{GQA} & \textbf{AI2D} & \textbf{TextVQA} & \textbf{DocVQA} & \textbf{POPE} & \textbf{MME} \\
\noalign{\global\arrayrulewidth=0.4pt}
\hline\hline
\rowcolor{white}
InternVL3-2B & 80.1 & 56.1 & 60.7 & 77.6 & 77.0 & 85.9 & 89.6 & 2221.2 \\
\rowcolor{bodygray}
InternVL3-8B & \bf 81.8 & \bf 61.9 & 63.2 & \bf 83.9 & \bf 78.9 & \bf 91.2 & 91.1 & \bf 2415.4 \\
\rowcolor{white}
SELF1E-2B & 77.7 & 48.5 & 61.5 & 71.9 & 71.7 & 79.8 & 89.4 & 2014.6 \\
\rowcolor{bodygray}
SELF1E-8B & 80.2 & 54.0 & 64.1 & 77.2 & 72.3 & 84.4 & 91.1 & 2265.1 \\
\noalign{\global\arrayrulewidth=0.4pt}
\arrayrulecolor{oursbg!85!black}
\hdashline
\arrayrulecolor{black}
\noalign{\global\arrayrulewidth=\VTUoriginalrulewidth\relax}
\rowcolor{oursbg}
\textbf{\textit{VTU-2B}} & 77.9 & 49.0 & 61.9 & 73.1 & 72.2 & 79.9 & 91.2 & 2084.4 \\
\rowcolor{oursbg}
\textbf{\textit{VTU-8B}} & 81.6 & 55.8 & \bf 67.1 & 82.9 & 74.7 & 88.5 & \bf 92.3 & 2301.4 \\
\noalign{\hrule height 0.6pt}
\end{tabular}
\end{table}

\begin{figure}[t]
\centering
\ifdefined\VTUablationleftbox\else\newsavebox{\VTUablationleftbox}\fi
\ifdefined\VTUablationrightbox\else\newsavebox{\VTUablationrightbox}\fi
\edef\VTUablationpanelwidth{\the\dimexpr0.49\linewidth\relax}
\setbox\VTUablationleftbox=\vbox{%
\hsize=\VTUablationpanelwidth\relax
\linewidth=\hsize
\centering
\captionof{table}{Effectiveness of token selection, router supervision, and router variants. \#Cand. is the mean number of coarse-grained candidate visual tokens selected by the router.}
\label{tab:ablation}
\par\vfill
\begingroup
\tiny
\ifdefined\VTUablationwidthbox\else\newsavebox{\VTUablationwidthbox}\fi
\long\def\VTUfillablationtable#1{%
  \sbox{\VTUablationwidthbox}{\setlength{\tabcolsep}{0pt}#1}%
  \setlength{\tabcolsep}{\dimexpr(\linewidth-\wd\VTUablationwidthbox)/14\relax}%
  \ifdim\tabcolsep<0pt
    \PackageWarning{VTUtables}{Natural ablation table width exceeds its minipage}%
    \setlength{\tabcolsep}{0pt}%
  \fi
  #1%
}
\edef\VTUselectionrulewidth{\the\arrayrulewidth}
\setlength{\arrayrulewidth}{0.4pt}
\VTUfillablationtable{%
\begin{tabular}{l!{\vrule width 0.4pt}cc:cc:cc}
\noalign{\hrule height 0.6pt}
\rowcolor{headergray}
 & \multicolumn{2}{c:}{\textbf{RefCOCO}} &
 \multicolumn{2}{c:}{\textbf{RefCOCO+}} &
 \multicolumn{2}{c}{\textbf{RefCOCOg}} \\
\rowcolor{headergray}
\multirow[l]{-2}{*}{\textbf{Components}} &
cIoU & \#Cand. & cIoU & \#Cand. & cIoU & \#Cand. \\
\noalign{\global\arrayrulewidth=0.4pt}
\hline\hline
\rowcolor{white}
SELF1E-SEG-2B (Baseline) & 84.3 & - & 78.9 & - & 80.4 & - \\
\noalign{\global\arrayrulewidth=0.4pt}
\hline
\rowcolor{bodygray}
\multicolumn{7}{l}{\bf \textit{(a) Token Selection}} \\
\rowcolor{white}
Random & 80.7 & - & 77.3 & - & 79.0 & - \\
\rowcolor{bodygray}
Uniform & 82.1 & - & 78.6 & - & 79.8 & - \\
\rowcolor{white}
\textbf{\textit{Router (ours)}} & \bf 85.0 & 28.1 & \bf 81.3 & 28.2 & \bf 82.8 & 26.4 \\
\noalign{\global\arrayrulewidth=0.4pt}
\hline
\rowcolor{bodygray}
\multicolumn{7}{l}{\bf \textit{(b) Router Supervision}} \\
\rowcolor{white}
Full foreground & 82.7 & 50.3 & 79.8 & 53.2 & 80.8 & 50.6 \\
\rowcolor{bodygray}
Mixed-region & 84.8 & 30.5 & 81.1 & 30.7 & 82.4 & 30.0 \\
\rowcolor{white}
\textbf{\textit{Mixed-region + Skip (ours)}} & \bf 85.0 & 28.1 & \bf 81.3 & 28.2 & \bf 82.8 & 26.4 \\
\noalign{\global\arrayrulewidth=0.4pt}
\hline
\rowcolor{bodygray}
\multicolumn{7}{l}{\bf \textit{(c) Router Variants}} \\
\rowcolor{white}
Router (MLP$\times$1) & \bf 85.0 & 27.8 & 81.0 & 28.0 & 81.9 & 27.5 \\
\rowcolor{bodygray}
\textbf{\textit{Router (MLP$\times$2) (ours)}} & \bf 85.0 & 28.1 & \bf 81.3 & 28.2 & \bf 82.8 & 26.4 \\
\rowcolor{white}
Router (MLP$\times$3) & 84.6 & 29.1 & 80.7 & 28.1 & 81.8 & 26.8 \\
\noalign{\global\arrayrulewidth=\VTUselectionrulewidth\relax}
\noalign{\hrule height 0.6pt}
\end{tabular}%
}
\par
\endgroup
\unskip\kern0pt
}
\setbox\VTUablationrightbox=\vbox{%
\hsize=\VTUablationpanelwidth\relax
\linewidth=\hsize
\centering
\IfFileExists{figs/budget_performance_latency_preview.pdf}{%
  \includegraphics[width=\linewidth]{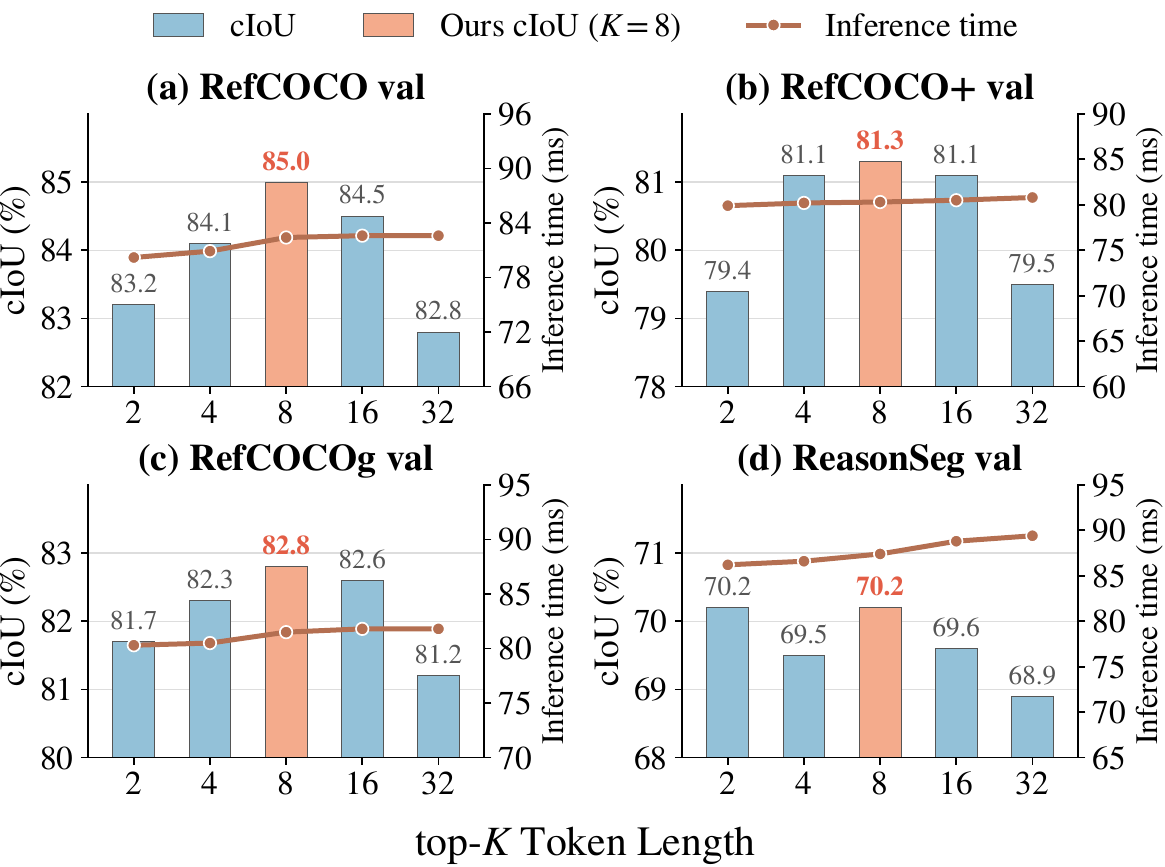}%
}{%
  \includegraphics[width=\linewidth]{figs/topk.pdf}%
}
\par\vfill
\captionof{figure}{Impact of the top-$K$ token length on performance and inference latency.}
\label{fig:top-k}
\par\unskip
\ifdim\prevdepth>0pt
  \xdef\VTUablationcaptiondepth{\the\prevdepth}%
\else
  \gdef\VTUablationcaptiondepth{0pt}%
\fi
\kern0pt
}
\edef\VTUablationpanelheight{\the\dimexpr
  \ht\VTUablationleftbox+\dp\VTUablationleftbox
  +\VTUablationcaptiondepth\relax}
\ifdim\dimexpr\ht\VTUablationrightbox+\dp\VTUablationrightbox\relax
  >\VTUablationpanelheight\relax
  \edef\VTUablationpanelheight{\the\dimexpr
    \ht\VTUablationrightbox+\dp\VTUablationrightbox\relax}
\fi
\wd\VTUablationleftbox=\VTUablationpanelwidth\relax
\wd\VTUablationrightbox=\VTUablationpanelwidth\relax
\noindent
\hbox to \linewidth{%
\vtop to \VTUablationpanelheight{%
  \hsize=\VTUablationpanelwidth\relax
  \hrule width \VTUablationpanelwidth height 0pt
  \unvcopy\VTUablationleftbox
  \unskip\kern\VTUablationcaptiondepth\relax
}\hfill
\vtop to \VTUablationpanelheight{%
  \hsize=\VTUablationpanelwidth\relax
  \hrule width \VTUablationpanelwidth height 0pt
  \unvcopy\VTUablationrightbox
  \unskip\kern0pt
}%
}\par
\end{figure}

\textbf{Impact of Token Selection Strategies.}
To validate the impact of our router selection strategy, we compare two common token selection methods: \ding{182} random selection, which randomly selects tokens from the coarse-grained visual grid. \ding{183} uniform selection, which selects spatially distributed tokens uniformly across the grid. As shown in \Table~\ref{tab:ablation}\textcolor{mylinkcolor}{(a)}, our strategy achieves the best results across three datasets, whereas both non-adaptive methods perform worse than the baseline. These results indicate that introducing arbitrary visual tokens does not universally yield improvement.

\textbf{Impact of Router Supervision.}
We investigate the impact of different router supervision strategies on the final performance, including full foreground supervision, mixed-region supervision, and mixed-region supervision with simple-sample skipping. We also report the number of candidate coarse-grained tokens selected by the router. As shown in \Table~\ref{tab:ablation}\textcolor{mylinkcolor}{(b)}, compared with full foreground supervision, our mixed-strategy supervision reduces the average number of candidate tokens by approximately 44\%$\sim$48\% across three datasets while achieving superior segmentation performance. This indicates that visual information from mixed regions can provide more effective visual evidence to yield better segmentation results. For homogeneous foreground regions, incorporating extra tokens brings marginal gains. Furthermore, the simple-sample skip strategy further cuts down the number of candidates while retaining strong performance, which demonstrates the flexibility of our method across various scenarios.

\textbf{Router Variants.}
We compare three router variants in RefCOCO/+/g datasets, and the results are shown in \Table~\ref{tab:ablation}\textcolor{mylinkcolor}{(c)}. MLP$\times$2 achieves the best performance across all three datasets. Compared with MLP$\times$1, it maintains the same cIoU on RefCOCO while improving cIoU by 0.3\% and 0.9\% on RefCOCO+ and RefCOCOg, respectively. In contrast, MLP$\times$3 reduces the average cIoU across the three datasets by approximately 0.7\%. This validates the effectiveness of the MLP$\times$2 router in selecting fine-grained visual tokens that are beneficial for segmentation, while showing that further increasing router complexity yields no additional performance gains.

\textbf{Impact of the top-$K$ Token Length.}
We analyze the segmentation performance and inference latency under different top-$K$ settings ($K\in\{2,4,8,16,32\}$), with the results shown in \Figure~\ref{fig:top-k}. Our method achieves the best performance at $K=8$ across all four benchmarks, indicating that introducing only a small number of effective visual tokens is sufficient to obtain the best results. A smaller $K$ limits the visual details available to the model, potentially excluding some target-relevant tokens from subsequent segmentation. However, performance declines on all four benchmarks when $K>8$, indicating that increasing the number of visual tokens does not yield sustained performance gains. We attribute this phenomenon to excessive tokens containing redundant or noisy information, which interferes with the model’s exploitation of critical details. 

\begin{table}[t]
\centering
\caption{Comparison of boundary quality and segmentation performance on small and thin objects.}
\label{tab:boundary}
\begingroup
\scriptsize
\setlength{\tabcolsep}{3pt}
\begin{tabular}{
    >{\centering\arraybackslash}m{\dimexpr0.17\linewidth-2\tabcolsep\relax}
    >{\centering\arraybackslash}m{\dimexpr0.23\linewidth-2\tabcolsep\relax}!{\vrule width 0.4pt}
    *{3}{>{\centering\arraybackslash}m{\dimexpr0.20\linewidth-2\tabcolsep\relax}}
}
\noalign{\hrule height 0.6pt}
\rowcolor{headergray}
\textbf{Datasets} & \textbf{Methods} & \textbf{Boundary IoU} & \textbf{Small-object cIoU} & \textbf{Thin-object cIoU} \\
\noalign{\global\arrayrulewidth=0.4pt}
\hline\hline
\rowcolor{white}
 & SELF1E-SEG-2B & 60.1 & 72.1 & 71.2 \\
\rowcolor{bodygray}
\multirow{-2}{*}{RefCOCO} & \bf \textit{VTU-2B} & \bf 66.4 (+6.3) & \bf 78.3 (+6.2) & \bf 77.1 (+5.9) \\
\noalign{\hrule height 0.4pt}
\rowcolor{white}
 & SELF1E-SEG-2B & 56.6 & 64.8 & 63.9 \\
\rowcolor{bodygray}
\multirow{-2}{*}{RefCOCO+} & \bf \textit{VTU-2B} & \bf 64.3 (+7.7) & \bf 72.5 (+7.7) & \bf 72.3 (+8.4) \\
\noalign{\hrule height 0.4pt}
\rowcolor{white}
 & SELF1E-SEG-2B & 58.4 & 66.9 & 68.5 \\
\rowcolor{bodygray}
\multirow{-2}{*}{RefCOCOg} & \bf \textit{VTU-2B} & \bf 64.9 (+6.5) & \bf 72.5 (+5.6) & \bf 74.2 (+5.7) \\
\noalign{\hrule height 0.6pt}
\end{tabular}
\endgroup
\end{table}

\subsection{Further Analysis}
\textbf{Analysis of Boundary Quality and Small/Thin Objects.}
To evaluate the effectiveness of our method in improving object boundaries and segmenting small and thin objects, we conduct targeted analyses on the validation sets of RefCOCO, RefCOCO+, and RefCOCOg. We use Boundary IoU~\citep{biou} to assess boundary quality. Small objects are defined as those whose ground-truth masks occupy at most 10\% of the image area, while thin objects are identified by a minimum-area rotated bounding rectangle with an aspect ratio of at least 3. As shown in Table~\ref{tab:boundary}, {\bf \textit{VTU}} improves Boundary IoU by 6.3\%$\sim$7.7\% across the three datasets, while increasing small-object and thin-object cIoU by 5.6\%$\sim$7.7\% and 5.7\%$\sim$8.4\%, respectively. These consistent improvements indicate that fine-grained visual token unfolding benefits not only boundary delineation but also objects whose segmentation is particularly sensitive to local spatial details. Although the occupancy threshold can exclude cells with very little foreground, the aggregate gains on both subsets suggest that this filtering does not preclude improvements for small and thin objects. Additional qualitative comparisons in the Appendix~\ref{app:boundary_small_thin}.

\begin{figure}[t]
\centering
\begingroup
\ifdefined\VTUskipleftbox\else\newsavebox{\VTUskipleftbox}\fi
\ifdefined\VTUscalerightbox\else\newsavebox{\VTUscalerightbox}\fi
\edef\VTUskippanelwidth{\the\dimexpr0.49\linewidth\relax}
\setbox\VTUskipleftbox=\vbox{%
\hsize=\VTUskippanelwidth\relax
\linewidth=\hsize
\centering
\includegraphics[width=\linewidth]{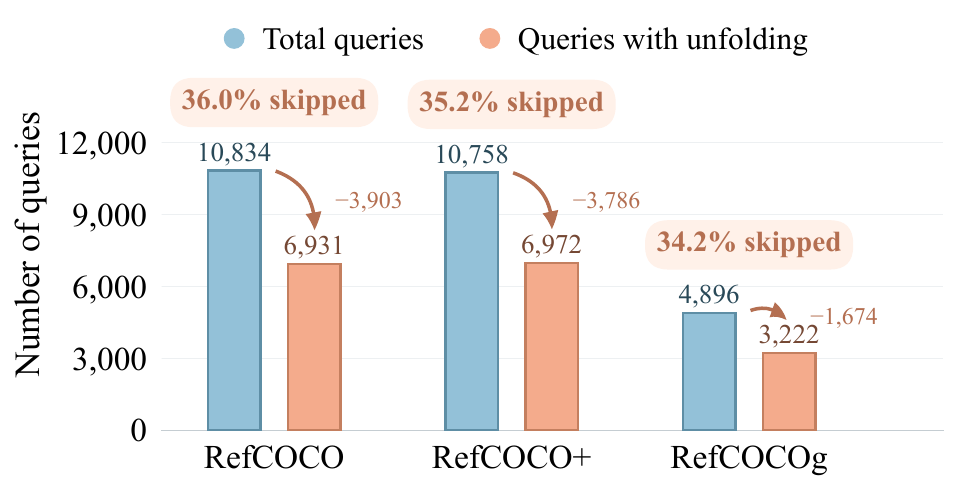}
\par\vfill
\captionof{figure}{Query-level unfolding skip rates across three referring segmentation benchmarks.}
\label{fig:skip}
\par\unskip
\ifdim\prevdepth>0pt
  \xdef\VTUskipcaptiondepth{\the\prevdepth}%
\else
  \gdef\VTUskipcaptiondepth{0pt}%
\fi
\kern0pt
}
\setbox\VTUscalerightbox=\vbox{%
\hsize=\VTUskippanelwidth\relax
\linewidth=\hsize
\centering
\captionof{table}{Effect of model scale on foreground and mixed-region selection. Mixed-region selection improves both model sizes, with larger gains on the 8B model. Results are cIoU (\%).}
\label{tab:model_scale}
\par\vspace{4pt}
\begingroup
\tiny
\renewcommand{\arraystretch}{1.5}
\ifdefined\VTUscalewidthbox\else\newsavebox{\VTUscalewidthbox}\fi
\long\def\VTUfillscaletable#1{%
  \sbox{\VTUscalewidthbox}{\setlength{\tabcolsep}{0pt}#1}%
  \setlength{\tabcolsep}{\dimexpr(\linewidth-\wd\VTUscalewidthbox)/10\relax}%
  \ifdim\tabcolsep<0pt
    \PackageWarning{VTUtables}{Natural model-scale table width exceeds its minipage}%
    \setlength{\tabcolsep}{0pt}%
  \fi
  #1%
}
\edef\VTUscalerulewidth{\the\arrayrulewidth}
\setlength{\arrayrulewidth}{0.4pt}
\VTUfillscaletable{%
\begin{tabular}{l!{\vrule width 0.4pt}cc:cc}
\noalign{\hrule height 0.6pt}
\rowcolor{headergray}
 & \multicolumn{2}{c:}{\textbf{\textit{VTU-2B}}} & \multicolumn{2}{c}{\textbf{\textit{VTU-8B}}} \\
\rowcolor{headergray}
\multirow[l]{-2}{*}{\textbf{Dataset}} & Foreground & Mixed-region & Foreground & Mixed-region \\
\noalign{\global\arrayrulewidth=0.4pt}
\hline\hline
\rowcolor{white}
RefCOCO & 82.7 & \textbf{85.0} (+2.3) & 84.1 & \textbf{87.3} (+3.2) \\
\rowcolor{bodygray}
RefCOCO+ & 79.8 & \textbf{81.3} (+1.5) & 81.9 & \textbf{83.8} (+1.9) \\
\rowcolor{white}
RefCOCOg & 80.8 & \textbf{82.8} (+2.0) & 82.7 & \textbf{84.9} (+2.2) \\
\noalign{\global\arrayrulewidth=0.4pt}
\hline
\rowcolor{bodygray}
\textbf{Avg.} & 81.1 & \textbf{83.0} (+1.9) & 82.9 & \textbf{85.3} (+2.4) \\
\noalign{\global\arrayrulewidth=\VTUscalerulewidth\relax}
\noalign{\hrule height 0.6pt}
\end{tabular}%
}
\par
\endgroup
\unskip\kern0pt
}
\edef\VTUskippanelheight{\the\dimexpr
  \ht\VTUscalerightbox+\dp\VTUscalerightbox
  +\VTUskipcaptiondepth\relax}
\ifdim\dimexpr\ht\VTUskipleftbox+\dp\VTUskipleftbox\relax
  >\VTUskippanelheight\relax
  \edef\VTUskippanelheight{\the\dimexpr
    \ht\VTUskipleftbox+\dp\VTUskipleftbox\relax}
\fi
\wd\VTUskipleftbox=\VTUskippanelwidth\relax
\wd\VTUscalerightbox=\VTUskippanelwidth\relax
\noindent
\hbox to \linewidth{%
\vtop to \VTUskippanelheight{%
  \hsize=\VTUskippanelwidth\relax
  \hrule width \VTUskippanelwidth height 0pt
  \unvcopy\VTUskipleftbox
  \unskip\kern0pt
}\hfill
\vtop to \VTUskippanelheight{%
  \hsize=\VTUskippanelwidth\relax
  \hrule width \VTUskippanelwidth height 0pt
  \unvcopy\VTUscalerightbox
  \unskip\vfill\kern\VTUskipcaptiondepth\relax
}%
}\par
\endgroup
\end{figure}

\textbf{Analysis of Unfolding Skip Rates.}
To quantify how often the router skips unfolding, we measure the proportion of queries for which no additional visual tokens are introduced. As shown in Figure~\ref{fig:skip}, the skip rates are 36.0\%, 35.2\%, and 34.2\% on RefCOCO, RefCOCO+, and RefCOCOg, respectively. These consistent rates indicate that unfolding is skipped for approximately one-third of queries, rather than only in rare cases. The mechanism therefore reduces unnecessary token expansion while retaining the option to incorporate fine-grained visual information when needed.

\textbf{Effect of Model Scale.}
We further analyze how model capacity affects the benefits of fine-grained visual refinement. As shown in Table~\ref{tab:model_scale}, when scaling InternVL3 from 2B to 8B, the average cIoU advantage of mixed-region selection over foreground selection increases from approximately 1.9\% to 2.4\%. This trend suggests that larger models can derive greater benefit from targeted fine-grained information. One possible explanation is that stronger vision–language modeling capabilities enable more effective discrimination and integration of local features at foreground–background transitions. Model scale and fine-grained refinement thus appear complementary, as informative spatial details benefit models of different sizes, while greater model capacity facilitates the use of such details for precise segmentation.

\section{Conclusion}
In this paper, we propose {\bf \textit{VTU}}, a query-guided visual token unfolding method. Our method selectively introduces fine-grained visual tokens to directly perform in image-language interactions before mask prediction. Extensive experiments demonstrate that our method achieves \textit{SOTA} performance on diverse segmentation tasks across different model scales, with only a small number of additional visual tokens, while preserving general visual understanding capabilities. We hope our work paves the way for enhancing the precise segmentation capacity of MLLMs.

\section*{AI Use Statement}
We used generative AI tools to assist with dataset preparation and reformatting, manuscript organization, drafting, translation, language editing, and \LaTeX{} typesetting. We carefully reviewed all AI-assisted content and take full responsibility for the final manuscript.

\section*{Reproducibility Statement}
We describe the {\bf \textit{VTU}} architecture, visual token unfolding mechanism, and training objectives in the main paper. Additional details on router label construction are provided in \Appendix~\ref{app:router_label_construction}, while instruction templates, trainable modules, and optimization settings are detailed in \Appendix~\ref{app:training_details}. Datasets splits and sampling strategies are documented in \Appendix~\ref{app:datasets_and_baselines}.

\bibliography{iclr2027_conference}
\bibliographystyle{iclr2027_conference}

\newpage
\appendix

\vskip 0.2in
\hrule
\startcontents[sections]
\printcontents[sections]{}{1}{\setcounter{tocdepth}{3}}
\vskip 0.2in
\hrule

\section{Implementation and Architectural Details}

\subsection{Router Label Construction}
\label{app:router_label_construction}

\begin{figure}[h]
\centering
\includegraphics[width=\linewidth]{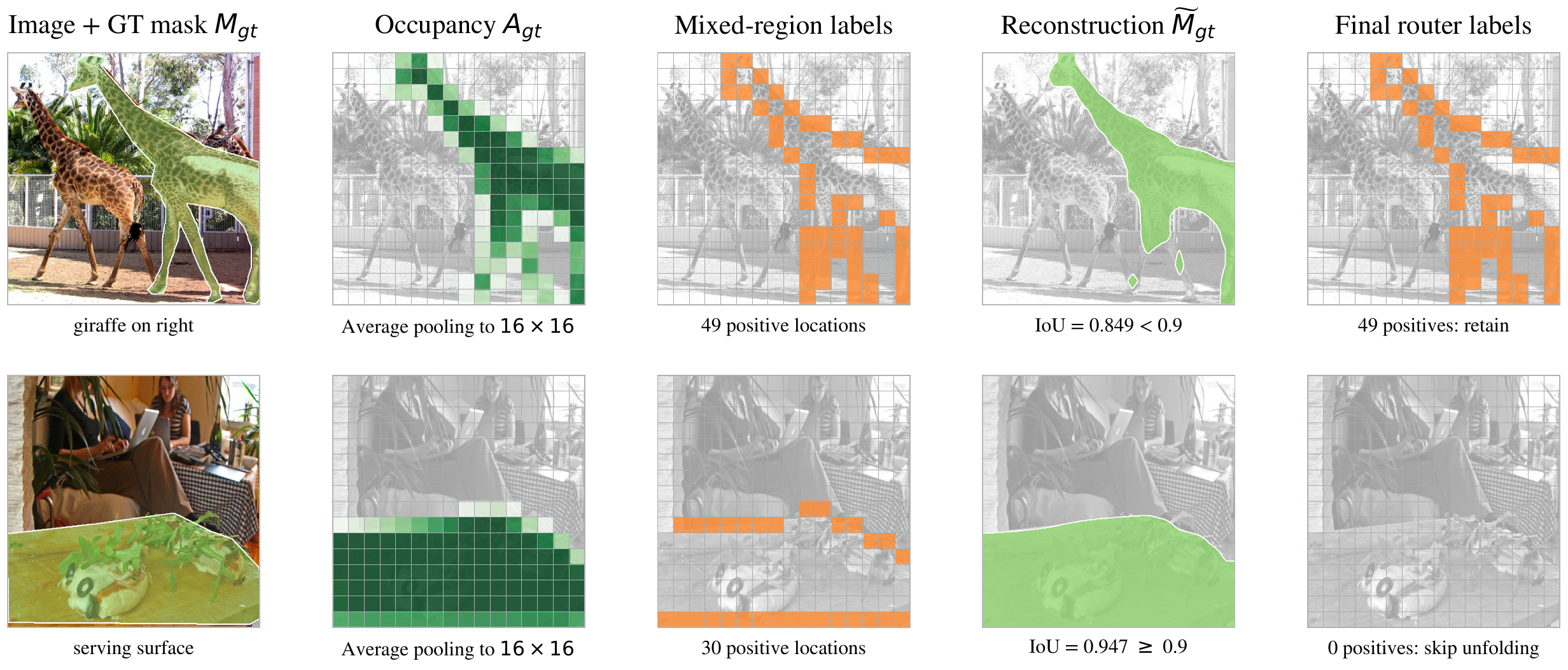}
\caption{Construction of router labels. We propose a mixed-region supervision and simple-sample skipping strategy.}
\label{fig:app_router_labels}
\end{figure}

Router supervision aims to guide MLLMs toward local details that are difficult to preserve in coarse-grained representations while reducing unnecessary unfolding for simple targets. To this end, we introduce mixed-region supervision and a simple-sample skipping strategy, as shown in \Figure~\ref{fig:app_router_labels}. We show the ground-truth mask, foreground occupancy on the coarse-grained grid, mixed-region labels, the reconstructed mask, and the final router labels (from left to right). Shades of green indicate foreground occupancy, while orange highlights positive locations designated for unfolding. For the giraffe (first row), mixed-region labels are concentrated around the object contour and thin structures, whereas homogeneous foreground interiors remain unmarked. For the target in the second row, the reconstruction IoU exceeds the threshold of 0.9, indicating that the coarse-grained grid already preserves its overall shape well. All router labels for this sample are set to zero to discourage unnecessary unfolding. The pseudocode for router label construction is illustrated in \Algorithm~\ref{alg:app_router_labels}.

\begin{table*}[h]
\centering
\scriptsize
\setlength{\tabcolsep}{3pt}
\caption{Trainable components and training settings of {\bf \textit{VTU}}. Parameter counts are rounded to millions (M).}
\label{tab:app_trainable_modules}
\setlength{\arrayrulewidth}{0.4pt}

\begin{tabular}{
    >{\raggedright\arraybackslash}p{\dimexpr .38\linewidth-2\tabcolsep\relax}
    >{\raggedright\arraybackslash}p{\dimexpr .36\linewidth-2\tabcolsep\relax}!{\vrule width 0.4pt}
    >{\centering\arraybackslash}p{\dimexpr .26\linewidth-2\tabcolsep-0.4pt\relax}
}
\noalign{\hrule height 0.6pt}
\rowcolor{bodygray}
\multicolumn{3}{l}{\textbf{(a) Trainable components}} \\
\hline
\rowcolor{headergray}
\textbf{Component} &
\textbf{Parameters / Target Layers} &
\textbf{Params. (2B / 8B)} \\
\hline\hline

\rowcolor{white}
Visual encoder: attention &
$W_{\mathrm{qkv}},\,W_{\mathrm{proj}}$ &
19M / 9M \\

\rowcolor{bodygray}
Visual encoder: feed-forward &
$W_{\mathrm{fc1}},\,W_{\mathrm{fc2}}$ &
31M / 16M \\

\rowcolor{white}
Language model: attention &
$W_q,\,W_k,\,W_v,\,W_o$ &
35M / 40M \\

\rowcolor{bodygray}
Language model: feed-forward &
$W_{\mathrm{gate}},\,W_{\mathrm{up}},\,W_{\mathrm{down}}$ &
113M / 121M \\
\hline

\rowcolor{white}
Shared vision--language projector &
$P$ &
9M / 28M \\

\rowcolor{bodygray}
Input token embeddings &
$E\in\mathbb{R}^{|\mathcal{V}|\times d}$ &
233M / 544M \\

\rowcolor{white}
Language model output head &
$W_{\mathrm{head}}\in\mathbb{R}^{|\mathcal{V}|\times d}$ &
233M / 544M \\
\hline

\rowcolor{bodygray}
Router: query/key MLPs &
$W_q^{\mathrm{router}},\,W_k^{\mathrm{router}}$ &
5M / 26M \\

\rowcolor{white}
Router: normalization &
$\operatorname{LN}_q,\,\operatorname{LN}_k$ &
$<1$M / $<1$M \\
\hline

\rowcolor{headergray}
\textbf{Overall} &
- & \textbf{$\sim$677M / $\sim$1327M} \\
\noalign{\hrule height 0.6pt}
\end{tabular}

\vspace{5pt}
\begin{tabular}{
    >{\raggedright\arraybackslash}p{\dimexpr .52\linewidth-2\tabcolsep\relax}!{\vrule width 0.4pt}
    >{\centering\arraybackslash}p{\dimexpr .24\linewidth-2\tabcolsep\relax}
    >{\centering\arraybackslash}p{\dimexpr .24\linewidth-2\tabcolsep-0.4pt\relax}
}
\noalign{\hrule height 0.6pt}
\rowcolor{bodygray}
\multicolumn{3}{l}{\textbf{(b) Training settings}} \\
\hline
\rowcolor{headergray}
\textbf{Hyperparameter} & \textbf{2B} & \textbf{8B} \\
\hline\hline
Backbone & InternVL3-2B & InternVL3-8B \\
\rowcolor{bodygray}
Backbone initialization & Official pretrained & Official pretrained \\
Router initialization & Random & Random \\
\rowcolor{bodygray}
LoRA rank (vision / language) & $128\,/\,128$ & $64\,/\,64$ \\
Optimizer & AdamW & AdamW \\
\rowcolor{bodygray}
Initial learning rate & $1\times10^{-4}$ & $6\times10^{-5}$ \\
Learning rate schedule & Cosine & Cosine \\
\rowcolor{bodygray}
Weight decay & $0$ & $0$ \\
Adam $(\beta_1,\beta_2)$ & $(0.9,0.95)$ & $(0.9,0.95)$ \\
\rowcolor{bodygray}
Adam $\epsilon$ & $10^{-8}$ & $10^{-8}$ \\
Maximum gradient norm & $1.0$ & $1.0$ \\
\rowcolor{bodygray}
Training GPUs & $8\times$ RTX 4090 & $8\times$ RTX 4090 \\
Training epochs & $1$ & $1$ \\
\rowcolor{bodygray}
Effective global batch size & $128$ & $128$ \\
Gradient accumulation & Enabled & Enabled \\
\rowcolor{bodygray}
Mixed precision & BF16 & BF16 \\
Gradient checkpointing & Enabled & Enabled \\
\rowcolor{bodygray}
top-$K$ token length $K$ & $8$ & $8$ \\
Filtering threshold $\tau$ & $0.5$ & $0.5$ \\
\rowcolor{bodygray}
Simple-sample threshold $\tau_{\mathrm{simple}}$ & $0.9$ & $0.9$ \\
Spatial downsampling factor $r$ & $2$ & $2$ \\
\rowcolor{bodygray}
Maximum additional visual tokens $r^2K$ & $32$ & $32$ \\
\noalign{\hrule height 0.6pt}
\end{tabular}
\end{table*}

\begin{algorithm}[t]
\caption{Router Label Construction}
\label{alg:app_router_labels}
\small
\begin{algorithmic}[1]
\Require Binary target mask $M_{\mathrm{gt}}$;
         coarse-grid size $(H_c,W_c)$;
         occupancy thresholds $(\alpha,\beta)=(0.1,0.9)$;
         simple-sample threshold $\tau_{\mathrm{simple}}=0.9$
\Ensure Binary router labels $\mathbf{y}$

\State Align $M_{\mathrm{gt}}$ to the image input resolution
       using nearest-neighbor interpolation
\State $Y \gets \mathbf{0}_{H_c \times W_c}$

\If{$\sum M_{\mathrm{gt}} = 0$}
    \State \Return $\operatorname{Flatten}(Y)$
    \Comment{Empty target}
\EndIf

\State $A_{\mathrm{gt}} \gets
    \operatorname{AdaptiveAvgPool}(M_{\mathrm{gt}}, (H_c,W_c))$
\State $Y \gets
    \mathbb{I}[\alpha < A_{\mathrm{gt}} < \beta]$
    \Comment{Mixed-region labels}

\State $\widetilde{M}_{\mathrm{gt}} \gets
    \mathbb{I}[
    \operatorname{BilinearUpsample}
    (A_{\mathrm{gt}}, \operatorname{size}(M_{\mathrm{gt}}))
    \geq 0.5]$
\State $q \gets
    \operatorname{IoU}(\widetilde{M}_{\mathrm{gt}}, M_{\mathrm{gt}})$

\If{$q > \tau_{\mathrm{simple}}$}
    \State $Y \gets \mathbf{0}_{H_c \times W_c}$
    \Comment{Skip unfolding for simple targets}
\EndIf

\State $\mathbf{y} \gets \operatorname{Flatten}(Y)$
    \Comment{Follow the coarse visual token order}
\State \Return $\mathbf{y}$
\end{algorithmic}
\end{algorithm}

\subsection{Training Details}
\label{app:training_details}
\textbf{Training Settings.}
We jointly train the MLLM and the proposed router. For the visual encoder, we apply LoRA to the joint QKV projection, the attention output projection, and the two linear layers of the feed-forward network. For the language model, LoRA is applied to the query, key, value, and output projections of self-attention, as well as the gate, up, and down projections of the feed-forward network in each Transformer layer. The pretrained weights of these modules remain frozen, and only the low-rank adaptation parameters are updated. We additionally fully fine-tune the shared vision–language projector, input token embeddings, and language modeling head. Embedding updates cover the entire vocabulary rather than only \texttt{<UNFOLD>} and \texttt{<SEG>}, supporting joint learning of segmentation and visual question answering. All router parameters are trainable. \Table~\ref{tab:app_trainable_modules} summarizes the parameter update settings for each module.

\textbf{Implementation of straight-through estimator in Router.}
During the model backpropagation process, the mask loss is backpropagated through segmentation representations to the language model and our Router module. However, the discrete threshold filtering and Top-$K$ selection within our routing module are inherently non-differentiable. For discrete routing decisions, we adopt the Straight-Through Estimator (STE)~\citep{ste}, enabling the routing module to be jointly optimized via explicit routing supervision and downstream task losses.

Straight-Through Estimator (STE) is a commonly used technique in neural network training. It aims to preserve discrete operations in the forward pass while providing usable surrogate gradients for the backward pass. Drawing on the implementation ideas from NeuralSort~\citep{NeuralSort} and differentiable top-K~\citep{top-k}, we adopt hard selection in the forward pass and soft sorting in the backward pass.

Specifically, let the selection probabilities of the Router for N coarse-grained visual location predictions be $p=\{p_1,...,p_N\}$, where a larger $p_i$ indicates that location $i$ has a higher priority for expansion. In the forward pass, threshold filtering and top-K selection are performed according to these probabilities to retain $m \le K$ locations. The selection result is represented by a matrix $H\in\{0,1\}^{m\times N}$. If the $j$-th selected location is $i$, then $H_{ji}=1$, otherwise, $H_{ji}=0$.

In backpropagation, to implement a differentiable surrogate path, we construct a soft sorting matrix $P$. Each row of $P$ corresponds to a rank, and each column corresponds to a candidate location. $P_{ji}$ denotes the continuous weight of assigning location $i$ to the $j$-th rank. For example, the first row represents the soft assignment of each candidate location to the highest rank, and the second row represents its soft assignment to the second-highest rank. Unlike hard sorting, where each rank corresponds to exactly one location, the weights in each row of soft sorting sum to 1 and vary continuously with the predicted probabilities from the Router, which enables the provision of surrogate gradients for sorting decisions.

For threshold filtering, we employ smooth gating and construct a soft selection matrix with the same shape as $H$:
\begin{equation}
    g_i=\sigma(\frac{p_i-\tau}{T_{g}}),\quad A_{ji}=P_{ji}g_i,\quad j=1,...,m,
\end{equation}
where $\sigma$ denotes the Sigmoid function, $\tau$ is the selection threshold, and $T_g>0$ controls the smoothness of gating. We then construct it using the straight-through estimator:
\begin{equation}
    A_{ST}=stopgrad(H-A)+A,\quad Z_j=\sum_{i}^{N}(A_{ST})_{ji}F_i.
\end{equation}
Among them, $stopgrad$ stands for stopping gradient propagation, $F_i$ is a set of fine-grained visual tokens corresponding to position $i$, and $Z_j$ is the $j$-th group of tokens fed into the subsequent segmentation process.

During the forward pass, $A_{ST} = H$, so the model still obtains fine-grained features via hard selection. During the backward pass, gradients are estimated through the derivative of the Router probability with respect to the soft selection matrix $A$, allowing the downstream task loss to participate in the optimization of the Router.

\textbf{Instruction Construction.}
We organize segmentation and VQA datasets into text-query pairs. As shown in \Example~\ref{example:instruction}, for referring segmentation, we use the original referring expressions to describe the targets. For generalized referring segmentation, masks associated with the same expression are merged, while expressions referring to absent targets are paired with empty masks. For reasoning segmentation, we retain the original implicit instructions and append an explicit segmentation request. During training, we randomly select from the corresponding segmentation prompt templates to introduce linguistic diversity. For open-vocabulary semantic segmentation, we convert semantic annotations into class-conditioned binary segmentation samples. Each query specifies a single category: all valid pixels belonging to that category are treated as foreground, and the remaining valid pixels as background. Ignored regions are excluded from mask supervision. We additionally construct negative queries using categories absent from the image and supervise them with empty masks. Positive and negative queries share the same instruction format, without explicitly indicating whether the target is present. Segmentation responses use \texttt{<UNFOLD><SEG>}, with selected fine-grained visual tokens inserted between these identifiers during model execution rather than included in the textual annotations. For VQA, we retain the original questions and answers, append a short-answer instruction to open-ended questions, and request an option letter for multiple-choice questions. We preserve the original multi-turn conversations in LLaVA-Instruct-150K. VQA responses do not contain segmentation identifiers.

\prompt[example:instruction]{
{\bf \textit{Referring segmentation and reasoning segmentation}}
\begin{itemize}[leftmargin=2em]
    \item Can you segment the \{expression\} in this image?
    \item Please segment the \{expression\} in this image.
    \item What is \{expression\} in this image? Please respond with a segmentation mask.
    \item What is \{expression\} in this image? Please output segmentation mask.
\end{itemize}
Response: \texttt{<UNFOLD><SEG>}

{\bf \textit{Open-vocabulary semantic segmentation}}
\begin{itemize}[leftmargin=2em]
    \item Can you segment the \{class\} in this image?
    \item Please segment the \{class\} in this image.
    \item What is \{class\} in this image? Please respond with a segmentation mask.
    \item What is \{class\} in this image? Please output segmentation mask.
\end{itemize}
Response: \texttt{<UNFOLD><SEG>}

{\bf \textit{Visual Question Answering}}
\begin{itemize}[leftmargin=2em]
    \item {\bf Q}: What color is the car? Answer the question using a single word or short phrase. {\bf A}: red.
    \item {\bf Q}: Which part of the plant absorbs water? A. Root B. Flower C. Leaf D. Fruit. Answer with the option letter only. {\bf A}: A.
    \item {\bf Q}: What is the invoice number? Answer the question using a single word or short phrase. {\bf A}: 1042.
    \item {\bf Q}: How many people are in the image? Answer the question using a single word or short phrase. {\bf A}: three.
\end{itemize}
}

\subsection{Datasets and Baselines}
\label{app:datasets_and_baselines}

\textbf{Datasets.}
We jointly train and evaluate on multiple datasets, with the splits and sampling settings summarized in \Table~\ref{tab:app_training_data_sampling}. Given the substantial differences in dataset sizes, we adopt task-level resampling to balance their contributions during training. Taking the sampling multiplier for VQA data as 1, we use multipliers of 3, 6, and 20 for referring, semantic, and reasoning segmentation, respectively. This increases the frequency of segmentation samples during training, with greater emphasis on the smaller reasoning segmentation dataset. Under this configuration, each training epoch comprises approximately 3.804M sample visits, with segmentation and VQA accounting for approximately 57\% and 43\%, respectively.

\begin{table*}[t]
\centering
\scriptsize
\setlength{\tabcolsep}{3pt}
\setlength{\arrayrulewidth}{0.4pt}
\caption{Training and evaluation datasets. Training counts and sample visits per epoch are reported in K ($10^3$) or M ($10^6$), rounded independently. Sampling multipliers apply only to training. ``*'' marks additional training datasets used only by {\bf \textit{VTU-2B$^*$/8B$^*$}} in Table~\ref{tab:ovss}.}
\label{tab:app_training_data_sampling}
\begin{tabular}{
    >{\raggedright\arraybackslash}m{\dimexpr .20\linewidth-2\tabcolsep\relax}!{\vrule width 0.4pt}
    >{\raggedright\arraybackslash}p{\dimexpr .39\linewidth-2\tabcolsep\relax}
    >{\centering\arraybackslash}p{\dimexpr .10\linewidth-2\tabcolsep\relax}!{\vrule width 0.4pt}
    >{\centering\arraybackslash}p{\dimexpr .10\linewidth-2\tabcolsep\relax}
    >{\centering\arraybackslash}p{\dimexpr .10\linewidth-2\tabcolsep\relax}
    >{\centering\arraybackslash}p{\dimexpr .12\linewidth-2\tabcolsep-0.4pt\relax}
}
\noalign{\hrule height 0.6pt}
\rowcolor{bodygray}
\multicolumn{6}{l}{\textbf{(a) Training datasets}} \\
\hline
\rowcolor{headergray}
\textbf{Task} & \textbf{Dataset} & \textbf{Split} &
\textbf{Original} & \textbf{Multiplier} & \textbf{Sampled} \\
\hline
 & RefCOCO~\citep{refcoco/refcoco+} & train & 120.62K & $3\times$ & 361.87K \\
 & RefCOCO+~\citep{refcoco/refcoco+} & train & 120.19K & $3\times$ & 360.57K \\
 & RefCOCOg~\citep{refcocog} & train & 80.51K & $3\times$ & 241.54K \\
\multirow[c]{-4}{=}{Referring segmentation} & RefCLEF~\citep{refclef} & train & 108.65K & $3\times$ & 325.96K \\
\hline
\rowcolor{bodygray}
Reasoning segmentation & ReasonSeg~\citep{lisa} & train & 0.239K & $20\times$ & 4.78K \\
\hline
 & COCO-Stuff~\citep{cocostuff} & train & 118.29K & $6\times$ & 709.72K \\
 & ADE20K$^*$~\citep{ade20k} & train & 20.21K & $6\times$ & 121.26K \\
 & PASCAL Context (PC-59)$^*$~\citep{context59} & train & 5.00K & $6\times$ & 29.99K \\
\multirow[c]{-4}{=}{Semantic segmentation} & PASCAL VOC (PAS-20)$^*$~\citep{pascal} & train & 1.46K & $6\times$ & 8.78K \\
\hline
\rowcolor{bodygray}
 & VQAv2~\citep{vqav2} & train & 443.76K & $1\times$ & 443.76K \\
\rowcolor{bodygray}
 & GQA~\citep{gqa} & train & 943.00K & $1\times$ & 943.00K \\
\rowcolor{bodygray}
 & OKVQA~\citep{okvqa} & train & 9.01K & $1\times$ & 9.01K \\
\rowcolor{bodygray}
 & TextVQA~\citep{textvqa} & train & 34.60K & $1\times$ & 34.60K \\
\rowcolor{bodygray}
 & AI2D~\citep{ai2d} & train & 12.41K & $1\times$ & 12.41K \\
\rowcolor{bodygray}
 & DocVQA~\citep{docvqa} & train & 39.46K & $1\times$ & 39.46K \\
\rowcolor{bodygray}
\multirow[c]{-7}{=}{VQA} & LLaVA-Instruct-150K~\citep{llava-instruct-150k} & train & 157.71K & $1\times$ & 157.71K \\
\hline
\rowcolor{headergray}
\textbf{Overall} & - & - & \textbf{2.215M} & - & \textbf{3.804M} \\
\noalign{\hrule height 0.6pt}
\end{tabular}

\vspace{5pt}
\begin{tabular}{
    >{\raggedright\arraybackslash}m{\dimexpr .31\linewidth-2\tabcolsep\relax}!{\vrule width 0.4pt}
    >{\raggedright\arraybackslash}p{\dimexpr .39\linewidth-2\tabcolsep\relax}!{\vrule width 0.4pt}
    >{\raggedright\arraybackslash}p{\dimexpr .31\linewidth-2\tabcolsep-0.4pt\relax}
}
\noalign{\hrule height 0.6pt}
\rowcolor{bodygray}
\multicolumn{3}{l}{\textbf{(b) Evaluation datasets}} \\
\hline
\rowcolor{headergray}
\textbf{Task} & \textbf{Dataset} & \textbf{Evaluation splits / subsets} \\
\hline
 & RefCOCO~\citep{refcoco/refcoco+} & val, testA, testB \\
 & RefCOCO+~\citep{refcoco/refcoco+} & val, testA, testB \\
\multirow[c]{-3}{=}{Referring segmentation} & RefCOCOg~\citep{refcocog} & val, test \\
\hline
\rowcolor{bodygray}
Generalized referring segmentation & gRefCOCO~\citep{grefcoco} & val, testA, testB \\
\hline
Reasoning segmentation & ReasonSeg~\citep{lisa} & val, test \\
\hline
\rowcolor{bodygray}
 & ADE20K (A-150)~\citep{ade20k} & val \\
\rowcolor{bodygray}
 & PASCAL Context (PC-59)~\citep{context59} & val \\
\rowcolor{bodygray}
\multirow[c]{-3}{=}{Open-vocabulary segmentation} & PASCAL VOC (PAS-20)~\citep{pascal} & val \\
\hline
 & VQAv2~\citep{vqav2} & val \\
 & OKVQA~\citep{okvqa} & val \\
 & GQA~\citep{gqa} & test-dev \\
 & AI2D~\citep{ai2d} & test \\
 & TextVQA~\citep{textvqa} & val \\
 & DocVQA~\citep{docvqa} & val \\
 & POPE~\citep{pope} & random, popular, adversarial \\
\multirow[c]{-8}{=}{VQA} & MME~\citep{mme} & perception and cognition (14 tasks) \\
\noalign{\hrule height 0.6pt}
\end{tabular}
\end{table*}

\textbf{Baselines.}
For a comprehensive comparison, we consider representative methods from two paradigms: \ding{182} \textit{Sequence-as-mask}: This paradigm represents target regions as structured token sequences, such as mask tokens or boundary coordinates, and generates these representations autoregressively. The resulting sequences are decoded directly into masks. We compare against VistaLLM~\citep{VistaLLM}, Text4Seg~\citep{text4seg}, HiMTok~\citep{himtok}, ALToLLM~\citep{alto}, STAMP~\citep{stamp}, and SAM4MLLM~\citep{sam4mllm}. \ding{183} \textit{Embedding-as-mask}: This paradigm represents targets using the hidden states of special segmentation tokens, which produce pixel-level predictions through a mask decoder or interactions with visual features. We compare against LISA~\citep{lisa}, PixelLM~\citep{pixellm}, GSVA~\citep{gsva}, u-LLaVA~\citep{u-llava}, LaSagnA~\citep{lasagna}, GLaMM~\citep{glamm}, VisionLLM v2~\citep{visionllmv2}, PSALM~\citep{psalm}, HyperSeg~\citep{hyperseg}, OMG-LLaVA~\citep{omg-llava}, UFO~\citep{ufo}, READ~\citep{read}, LIRA~\citep{lira}, and SELF1E~\citep{self1e}.

\section{Additional Experimental Analysis and Discussion}

\subsection{Model-based Supervision Strategy Analysis}
We further investigate a model-based router supervision strategy. Discrepancies between an existing segmentation model’s predictions and the ground-truth masks reveal regions where segmentation is inaccurate and may benefit from additional visual detail. We use SELF1E as the reference model to generate a binary mask $\widehat{M}$ for each training image–query pair. The pixel-wise disagreement between $\widehat{M}$ and the ground-truth mask $M_{\mathrm{gt}}$ defines an error map:
\begin{equation}
 E(x,y)=\mathbb{I}[\widehat M(x,y)\neq M_{\mathrm{gt}}(x,y)],\qquad
 e_i=\frac{1}{|\mathcal P_i|}\sum_{(x,y)\in\mathcal P_i}E(x,y),\qquad
 y_i^{\mathrm{err}}=\mathbb{I}[e_i>\eta],
\end{equation}
Here, $\mathcal{P}_i$ denotes the image region corresponding to the $i$-th coarse-grained location, and $\eta$ is the threshold on the fraction of misclassified pixels. These labels capture both false-negative and false-positive foreground predictions. The reference model is used only for offline training-label construction. Neither ground-truth masks nor the reference model is required during evaluation.

We evaluate model-based and mixed-region supervision both with and without the simple-sample skipping strategy. As shown in \Table~\ref{tab:app_model_based_supervision}, both supervision sources achieve comparable performance. With skipping enabled, mixed-region supervision outperforms model-based supervision by 0.3\% and 0.5\% on RefCOCO+ and RefCOCOg, respectively, while trailing by only 0.1\% on RefCOCO. Skipping consistently improves mixed-region supervision across all three datasets, whereas its effect on model-based supervision is mixed, slightly reducing performance on RefCOCOg. These results support mixed-region supervision with simple-sample skipping as an effective choice that avoids the additional offline inference required by a reference model.

\begin{table}[t]
\centering
\scriptsize
\setlength{\tabcolsep}{3pt}
\setlength{\arrayrulewidth}{0.4pt}
\edef\VTUoriginalrulewidth{\the\arrayrulewidth}
\caption{Comparison of model-based and mixed-region router supervision with and without simple-sample skipping. We report cIoU (\%) on the RefCOCO/+/g validation sets. We use SELF1E as an offline reference model for label construction. Best results are shown in \textbf{bold}.}
\label{tab:app_model_based_supervision}
\begin{tabular}{
    >{\raggedright\arraybackslash}m{\dimexpr .25\linewidth-2\tabcolsep\relax}!{\vrule width 0.4pt}
    >{\centering\arraybackslash}m{\dimexpr .17\linewidth-2\tabcolsep\relax}
    >{\centering\arraybackslash}m{\dimexpr .13\linewidth-2\tabcolsep\relax}!{\vrule width 0.4pt}
    *{3}{>{\centering\arraybackslash}m{\dimexpr (.45\linewidth-0.8pt)/3-2\tabcolsep\relax}}
}
\noalign{\hrule height 0.6pt}
\rowcolor{headergray}
\textbf{Supervision Strategy} & \textbf{Reference model} & \textbf{Skipping} & \textbf{RefCOCO} & \textbf{RefCOCO+} & \textbf{RefCOCOg} \\
\hline
\rowcolor{white}
Model-based & Required & \no & 85.0 & 80.7 & 82.5 \\
\rowcolor{bodygray}
Model-based & Required & \yes & \bf 85.1 & 81.0 & 82.3 \\
\rowcolor{white}
Mixed-region & Not required & \no & 84.8 & 81.1 & 82.4 \\
\noalign{\global\arrayrulewidth=0.4pt}
\arrayrulecolor{oursbg!85!black}
\hdashline
\arrayrulecolor{black}
\noalign{\global\arrayrulewidth=\VTUoriginalrulewidth\relax}
\rowcolor{oursbg}
\textbf{\textit{Mixed-region (ours)}} & Not required & \yes & 85.0 & \bf 81.3 & \bf 82.8 \\
\noalign{\hrule height 0.6pt}
\end{tabular}
\end{table}

\begin{table}[t]
\centering
\caption{Comparison between our method and visual-only routing.}
\label{tab:visual_only}
\begingroup
\scriptsize
\setlength{\tabcolsep}{3pt}
\begin{tabular}{
    >{\centering\arraybackslash}m{\dimexpr0.40\linewidth-2\tabcolsep\relax}!{\vrule width 0.4pt}
    *{3}{>{\centering\arraybackslash}m{\dimexpr0.20\linewidth-2\tabcolsep\relax}}
}
\noalign{\hrule height 0.6pt}
\rowcolor{headergray}
\textbf{Token selection} & \textbf{RefCOCO} & \textbf{RefCOCO+} & \textbf{RefCOCOg} \\
\noalign{\hrule height 0.4pt}
\rowcolor{white}Visual-only (VisionZip-based) & 80.6 & 78.2 & 79.4 \\
\rowcolor{bodygray}Query-guided (ours) & 85.0 & 81.3 & 82.8 \\
\rowcolor{white}GT-guided (Oracle) & \bf 85.8 & \bf 82.0 & \bf 83.5 \\
\noalign{\hrule height 0.6pt}
\end{tabular}
\endgroup
\end{table}

\subsection{Visual-only Routing Strategy Analysis}
We use query-guided routing to select the positions for token expansion. To further isolate the contribution of our query guidance, we evaluate the performance of the visual-only guided routing based on VisionZip~\citep{visionzip}, which scores each spatial location using the attention within the visual encoder without introducing representations related to text queries. We aggregate the scores into a coarse-grained grid over corresponding $2\times2$ regions, and then select up to 32 fine-grained tokens ($K=8$) for expansion. In addition, to measure the upper bound of improvement achievable by routing, we conduct GT-guided (Oracle) experiments. We bypass the Router's prediction and directly select unfolding positions based on Router labels constructed from the ground-truth mask. To maintain the same budget of at most 32 fine-grained tokens ($K=8$), when there are more than 8 positive GT label positions, we uniformly sample 8 positions without replacement, if there are fewer than 8, all positions are retained.

As shwon in Table~\ref{tab:visual_only}, we can find that query-guided routing outperforms visual-only routing across all three datasets, with improvements of 4.4\%, 3.1\%, and 3.4\% respectively. We attribute this to the fact that visual-only attention mainly reflects the overall information distribution of an image, yet visually salient regions are not necessarily the areas requiring fine-grained discrimination for the current query. For instance, for queries targeting different objects within the same image, the visual-only strategy does not adjust selected positions according to the referring expressions, and the limited expansion budget may be allocated to regions irrelevant to the target. In contrast, the query-guided routing can allocate fine-grained visual information conditioned on the current instruction. These results validate the effectiveness of query-guided routing. Compared with the GT-guided (Oracle) reference, our method has gaps of 0.8\%, 0.7\%, and 0.7\% on the three datasets, respectively. This indicates that the learned Router can achieve segmentation performance close to that of the GT-guided reference, while there remains room for improvement in position selection.

\begin{table*}[t]
\centering
\tiny
\setlength{\tabcolsep}{3pt}
\setlength{\arrayrulewidth}{0.4pt}
\edef\VTUoriginalrulewidth{\the\arrayrulewidth}
\caption{Performance comparison of MME benchmark.}
\label{tab:app_mme}
\begin{tabular}{
    >{\raggedright\arraybackslash}m{\dimexpr .16\linewidth-2\tabcolsep\relax}!{\vrule width 0.4pt}
    *{10}{>{\centering\arraybackslash}m{\dimexpr (.84\linewidth-0.4pt)/10-2\tabcolsep\relax}}
}
\noalign{\hrule height 0.6pt}
\rowcolor{headergray}
\multicolumn{11}{c}{\textbf{Perception}} \\
\hline
\rowcolor{headergray}
\textbf{Methods} & Existence & Count & Position & Color & Posters & Celebrity & Scene & Landmark & Artwork & OCR \\
\hline
\rowcolor{white}
InternVL3-2B & \textbf{195.00} & \textbf{165.00} & 136.67 & 170.00 & 157.48 & 155.00 & 156.25 & \textbf{163.75} & \textbf{156.75} & 155.00 \\
\rowcolor{bodygray}
SELF1E-2B & 190.00 & 140.00 & \textbf{153.33} & \textbf{175.00} & \textbf{164.29} & 159.41 & 160.25 & 156.50 & 140.50 & 102.50 \\
\noalign{\global\arrayrulewidth=0.4pt}
\arrayrulecolor{oursbg!85!black}
\hdashline
\arrayrulecolor{black}
\noalign{\global\arrayrulewidth=\VTUoriginalrulewidth\relax}
\rowcolor{oursbg}
\textbf{\textit{VTU-2B}} & 190.00 & 148.33 & 130.00 & \textbf{175.00} & 151.36 & \textbf{159.71} & \textbf{166.25} & 149.00 & 144.75 & \textbf{162.50} \\
\noalign{\hrule height 0.6pt}
\end{tabular}

\vspace{3pt}
\begin{tabular}{
    >{\raggedright\arraybackslash}m{\dimexpr .16\linewidth-2\tabcolsep\relax}!{\vrule width 0.4pt}
    *{4}{>{\centering\arraybackslash}m{\dimexpr (.84\linewidth-0.8pt)/5-2\tabcolsep\relax}}!{\vrule width 0.4pt}
    >{\centering\arraybackslash}m{\dimexpr (.84\linewidth-0.8pt)/5-2\tabcolsep\relax}
}
\noalign{\hrule height 0.6pt}
\rowcolor{headergray}
\multicolumn{6}{c}{\textbf{Cognition and Overall Score}} \\
\hline
\rowcolor{headergray}
\textbf{Methods} & \begin{tabular}[c]{@{}c@{}}Commonsense\\reasoning\end{tabular} & \begin{tabular}[c]{@{}c@{}}Numerical\\calculation\end{tabular} & \begin{tabular}[c]{@{}c@{}}Text\\translation\end{tabular} & \begin{tabular}[c]{@{}c@{}}Code\\reasoning\end{tabular} & \textbf{Overall score} \\
\hline
\rowcolor{white}
InternVL3-2B & 115.71 & \textbf{105.00} & \textbf{185.00} & \textbf{147.50} & \textbf{2221.2} \\
\rowcolor{bodygray}
SELF1E-2B & 97.86 & 100.00 & 162.50 & 112.50 & 2014.6 \\
\noalign{\global\arrayrulewidth=0.4pt}
\arrayrulecolor{oursbg!85!black}
\hdashline
\arrayrulecolor{black}
\noalign{\global\arrayrulewidth=\VTUoriginalrulewidth\relax}
\rowcolor{oursbg}
\textbf{\textit{VTU-2B}} & \textbf{125.00} & \textbf{105.00} & \textbf{185.00} & 92.50 & 2084.4 \\
\noalign{\hrule height 0.6pt}
\end{tabular}
\end{table*}

\begin{table}[t]
\centering
\caption{Generalization across different MLLM backbones.}
\label{tab:generalization}
\begingroup
\scriptsize
\setlength{\tabcolsep}{3pt}
\begin{tabular}{
    >{\centering\arraybackslash}m{\dimexpr0.28\linewidth-2\tabcolsep\relax}!{\vrule width 0.4pt}
    >{\centering\arraybackslash}m{\dimexpr0.15\linewidth-2\tabcolsep\relax}!{\vrule width 0.4pt}
    *{3}{>{\centering\arraybackslash}m{\dimexpr0.19\linewidth-2\tabcolsep\relax}}
}
\noalign{\hrule height 0.6pt}
\rowcolor{headergray}
\textbf{MLLM} & \textbf{Methods} & \textbf{RefCOCO} & \textbf{RefCOCO+} & \textbf{RefCOCOg} \\
\noalign{\hrule height 0.4pt}
\rowcolor{white}
 & SELF1E & 84.3 & 78.9 & 80.4 \\
\rowcolor{bodygray}
\multirow{-2}{*}{InternVL3-2B} & {\bf \textit{VTU}} & \textbf{85.0} (+0.7) & \textbf{81.3} (+2.4) & \textbf{82.8} (+2.4) \\
\noalign{\hrule height 0.4pt}
\rowcolor{white}
 & SELF1E & 84.5 & 78.6 & 81.1 \\
\rowcolor{bodygray}
\multirow{-2}{*}{Qwen2.5-VL-3B} & {\bf \textit{VTU}} & \textbf{86.1} (+1.6) & \textbf{81.9} (+3.3) & \textbf{83.6} (+2.5) \\
\noalign{\hrule height 0.4pt}
\rowcolor{white}
 & SELF1E & 83.9 & 77.4 & 79.7 \\
\rowcolor{bodygray}
\multirow{-2}{*}{Gemma-3-4B} & {\bf \textit{VTU}} & \textbf{86.4} (+2.5) & \textbf{82.3} (+4.9) & \textbf{83.9} (+4.2) \\
\noalign{\hrule height 0.6pt}
\end{tabular}
\endgroup
\end{table}

\subsection{Generalize to Other Multimodal Large Language Models}
To validate whether our method can be generalized to multimodal backbones other than InternVL3, we adapted and trained the SELF1E-style segmentation baseline and {\bf \textit{VTU}} on Qwen2.5-VL-3B~\citep{qwen2-vl} and Gemma-3-4B~\citep{gemma3} respectively. These two MLLMs adopt different visual encoding and spatial compression mechanisms:
\begin{itemize}
    \item {\bf Qwen2.5-VL-3B} employs a vision Transformer supporting dynamic resolution, which splits images into $14\times14$ pixel patches. Taking a $448\times448$ input as an example, the vision encoder generates $32\times32$ spatial tokens. Afterwards, the vision-language connector concatenates adjacent $2\times2$ features and projects them via a two-layer MLP, compressing the 1024 fine-grained tokens into 256 coarse-grained tokens, where each coarse-grained position corresponds to 4 fine-grained positions.
    \item {\bf Gemma-3-4B} uses the SigLIP~\citep{siglip} vision encoder to process each image view at a resolution of $896\times896$, producing $64\times64$ spatial tokens. Afterwards, 4096 fine-grained tokens are compressed into 256 coarse-grained tokens via 4×4 average pooling, which are then projected into the embedding space of the language model, where each coarse-grained position corresponds to 16 fine-grained positions.
\end{itemize}

As illustrated in Table~\ref{tab:generalization}, we can observe that {\bf \textit{VTU}} achieves consistent improvements across different multimodal backbones. Compared with the SELF1E segmentation baseline, {\bf \textit{VTU}} yields gains of 1.6\%, 3.3\%, and 2.5\% on Qwen2.5-VL-3B, and gains of 2.5\%, 4.9\%, and 4.2\% on Gemma-3-4B. Notably, the baseline performance on Gemma-3 is relatively low. One possible reason is that it adopts a higher spatial compression ratio. Each coarse-grained token is obtained by average pooling over $4\times4$ fine-grained positions, which weakens some local details before they are fed into the language model. After introducing {\bf \textit{VTU}}, the model can revisit query-related fine-grained visual features and achieve substantial improvements. This observation aligns with our design motivation of supplementing fine-grained visual evidence.

From a methodological perspective, the core of {\bf \textit{VTU}} is to supplement query-related fine-grained visual evidence rather than relying on one specific compression operation. When the visual representations input to the LLM undergo spatial compression or only provide coarse-grained information, the model’s access to local details may be restricted. By selectively introducing fine-grained features before compression, {\bf \textit{VTU}} enables the language model to further acquire such information before generating segmentation representations. Therefore, as long as the model retains accessible high-resolution visual features and can establish correspondences between coarse- and fine-grained positions, it is in principle eligible for {\bf \textit{VTU}} adaptation. The above results support that this design can function across different visual compression mechanisms.

\begin{table}[t]
\centering
\caption{Analysis of coarse-token reinsertion. Baseline denotes the results reported in SELF1E, while Baseline* uses the same training data mixture and sampling schedule as {\bf \textit{VTU}}.}
\label{tab:reinsertion}
\begingroup
\scriptsize
\setlength{\tabcolsep}{3pt}
\begin{tabular}{
    >{\centering\arraybackslash}m{\dimexpr0.31\linewidth-2\tabcolsep\relax}!{\vrule width 0.4pt}
    >{\centering\arraybackslash}m{\dimexpr0.21\linewidth-2\tabcolsep\relax}!{\vrule width 0.4pt}
    *{3}{>{\centering\arraybackslash}m{\dimexpr0.16\linewidth-2\tabcolsep\relax}}
}
\noalign{\hrule height 0.6pt}
\rowcolor{headergray}
\textbf{Variants} & \textbf{Max. Additional Tokens} & \textbf{RefCOCO} & \textbf{RefCOCO+} & \textbf{RefCOCOg} \\
\noalign{\hrule height 0.4pt}
\rowcolor{white}
Baseline & -- & 84.3 & 78.9 & 80.4 \\
\rowcolor{bodygray}
Baseline* & -- & 84.4 & 79.2 & 80.1 \\
\noalign{\hrule height 0.4pt}
\rowcolor{white}
 & 2 & 84.3 & 79.3 & 80.7 \\
\rowcolor{bodygray}
 & 4 & 84.4 & 79.2 & 80.9 \\
\rowcolor{white}
 & 8 & 84.2 & 79.0 & 80.6 \\
\rowcolor{bodygray}
 & 16 & 84.0 & 79.1 & 80.6 \\
\rowcolor{white}
 & 32 & 83.8 & 78.8 & 80.2 \\
\rowcolor{bodygray}
\multirow{-6}{*}{Coarse-token reinsertion} & 64 & 82.6 & 78.0 & 79.1 \\
\noalign{\global\arrayrulewidth=0.4pt}
\arrayrulecolor{oursbg!85!black}
\hdashline
\arrayrulecolor{black}
\rowcolor{oursbg}
\bf \textit{VTU (ours)} & 32 ($K=8$) & \textbf{85.0} & \textbf{81.3} & \textbf{82.8} \\
\noalign{\hrule height 0.6pt}
\end{tabular}
\endgroup
\end{table}

\subsection{Analysis of Coarse-token Reinsertion}
To further analyze the contribution of fine-grained visual information, we compare token unfolding with coarse-token reinsertion, which preserves routing mechanism but appends selected coarse-grained tokens instead of their fine-grained counterparts. We additionally evaluate a baseline using the same training data mixture and sampling schedule as {\bf \textit{VTU}} to assess the influence of the training configuration.

As shown in Table~\ref{tab:reinsertion}, matching the training configuration yields only minor performance changes. Coarse-token reinsertion provides modest gains at small budgets, but increasing the number of reinserted tokens does not consistently improve performance. With the same maximum budget of 32 additional tokens, {\bf \textit{VTU}} surpasses coarse-token reinsertion by 1.2\%, 2.5\%, and 2.6\% cIoU on RefCOCO, RefCOCO+, and RefCOCOg, respectively. Further increasement of coarse-grained tokens does not yield additional performance gains. Unlike reinsertion, which revisits existing compressed representations, unfolding exposes their constituent spatial features as individually accessible tokens. These results suggest that the benefits of {\bf \textit{VTU}} arise primarily from access to finer visual details, rather than simply reprocessing coarse-grained information or increasing the input length.

\subsection{More Analysis on VQA}
\label{app:vqa}
We further present detailed results of {\bf \textit{VTU-2B}} on MME and POPE to examine its general visual understanding capabilities and object hallucination behavior. As shown in \Table~\ref{tab:app_mme}, {\bf \textit{VTU-2B}} achieves an overall MME score of 2084.4, exceeding SELF1E-2B by 69.8 points, with improvements in scene recognition, OCR, and commonsense reasoning. In particular, its OCR and commonsense reasoning scores reach 162.50 and 125.00, respectively, surpassing both baselines. Nevertheless, its overall performance remains below the original InternVL3-2B, with degradation on tasks such as position recognition and code reasoning. These results indicate that improved segmentation does not necessarily translate into consistent gains across all general-purpose capabilities.

As shown in \Table~\ref{tab:app_pope}, {\bf \textit{VTU-2B}} achieves an overall POPE score of 91.2, compared with 89.6 for InternVL3-2B and 89.4 for SELF1E-2B. Across individual subsets, it obtains F1 scores of 93.68 and 92.04 on Random and Popular, respectively, and 88.09 on the more challenging Adversarial subset. Recall remains at 90.93\% across all three subsets, whereas precision drops to 85.41\% on Adversarial. This suggests that the model consistently identifies existing objects but remains susceptible to falsely predicting object presence under challenging negative queries. Overall, {\bf \textit{VTU}} retains competitive visual understanding performance alongside its segmentation capabilities, while challenging negative queries and certain cognitive tasks remain areas for improvement.

\begin{table}[t]
\centering
\scriptsize
\setlength{\tabcolsep}{3pt}
\setlength{\arrayrulewidth}{0.4pt}
\edef\VTUoriginalrulewidth{\the\arrayrulewidth}
\caption{Performance comparison of POPE benchmark.}
\label{tab:app_pope}
\begin{tabular}{
    >{\raggedright\arraybackslash}m{\dimexpr .22\linewidth-2\tabcolsep\relax}
    >{\raggedright\arraybackslash}m{\dimexpr .18\linewidth-2\tabcolsep\relax}!{\vrule width 0.4pt}
    *{4}{>{\centering\arraybackslash}m{\dimexpr (.44\linewidth-0.8pt)/4-2\tabcolsep\relax}}!{\vrule width 0.4pt}
    >{\centering\arraybackslash}m{\dimexpr .16\linewidth-2\tabcolsep\relax}
}
\noalign{\hrule height 0.6pt}
\rowcolor{headergray}
\textbf{Methods} & \textbf{Subset} & Acc & Prec & Rec & F1 & \textbf{Overall score} \\
\hline
\rowcolor{white}
InternVL3-2B & Overall & - & - & - & - & 89.6 \\
\rowcolor{bodygray}
SELF1E-2B & Overall & - & - & - & - & 89.4 \\
\noalign{\global\arrayrulewidth=0.4pt}
\arrayrulecolor{oursbg!85!black}
\hdashline
\arrayrulecolor{black}
\noalign{\global\arrayrulewidth=\VTUoriginalrulewidth\relax}
\rowcolor{oursbg}
 & Random & 93.87 & 96.60 & 90.93 & 93.68 & \\
\rowcolor{oursbg}
 & Popular & 92.13 & 93.17 & 90.93 & 92.04 & \\
\rowcolor{oursbg}
 & Adversarial & 87.70 & 85.41 & 90.93 & 88.09 & \\
\rowcolor{oursbg}
\multicolumn{1}{l}{\multirow[c]{-4}{*}{\textbf{\textit{VTU-2B}}}} & \textbf{Overall} & \textbf{91.23} & \textbf{91.48} & \textbf{90.93} & \textbf{91.21} & \multicolumn{1}{c}{\multirow[c]{-4}{*}{\textbf{91.2}}} \\
\noalign{\hrule height 0.6pt}
\end{tabular}
\end{table}

\subsection{Efficiency Analysis}
\textbf{Latency comparison with other methods.}
We summarize inference efficiency on a single NVIDIA RTX 4090. As shown in \Table~\ref{tab:app_memory}, with the default setting $K=8$, {\bf \textit{VTU-8B}} achieves an average latency of 114.1 ms (8.77 FPS), with a peak memory footprint of 16.6 GB. For reference, SELF1E reports a latency of 105.0 ms, compared with 250.0 ms for LISA and 961.5 ms for UFO. Under our fixed local evaluation settings, increasing $K$ from 2 to 32 raises latency from 111.5 ms to 125.1 ms, while memory consumption remains at 16.6 GB at the reported precision. Thus, larger unfolding number introduce modest memory overhead but increase inference time. Our default $K=8$ adds at most 32 fine-grained visual tokens, providing additional local visual evidence while maintaining a compact token count.

\textbf{Latency comparison with the no-unfolding baseline.}
We compare the latency of our method against the no-unfolding baseline. Specifically, we forced our model to directly output the segmentation token after generating the \texttt{<UNFOLD>} token without appending any fine-grained visual tokens. We measured the average latency per query and the per-image latency for semantic segmentation tasks with different numbers of categories.

As shown in Table~\ref{tab:latency_with_no_unfold}, {\bf \textit{VTU}} improves segmentation performance while introducing only limited additional latency. For single-query segmentation, the latency increases by just 0.7 ms and 8.0 ms for the 2B and 8B models, respectively. For semantic segmentation requiring class-specific queries, the additional cost accumulates with the number of categories, yet the relative latency increase remains below 10\% across all evaluated settings. Together with the segmentation results, these findings demonstrate that {\bf \textit{VTU}} achieves a favorable accuracy–efficiency trade-off by selectively introducing fine-grained visual information at modest computational cost.

\begin{table}[t]
\centering
\caption{Inference efficiency comparison on a single NVIDIA RTX 4090 GPU.}
\label{tab:app_memory}
\begingroup
\scriptsize
\setlength{\tabcolsep}{3pt}
\begin{tabular}{
    >{\centering\arraybackslash}m{\dimexpr0.40\linewidth-2\tabcolsep\relax}!{\vrule width 0.4pt}
    *{3}{>{\centering\arraybackslash}m{\dimexpr0.20\linewidth-2\tabcolsep\relax}}
}
\noalign{\hrule height 0.6pt}
\rowcolor{headergray}
\textbf{Method} & \textbf{Inference (ms)} & \textbf{FPS} & \textbf{Memory (GB)} \\
\noalign{\hrule height 0.4pt}
\rowcolor{white}LISA-7B & 250.0 & 4.00 & 19.2 \\
\rowcolor{bodygray}UFO-7B & 961.5 & 1.04 & 14.4 \\
\rowcolor{white}SELF1E-8B & 105.0 & 9.52 & 17.7 \\
\noalign{\hrule height 0.4pt}
\rowcolor{bodygray}{\bf \textit{VTU-8B}} ($K=2$) & 111.5 & 8.97 & 16.6 \\
\rowcolor{white}{\bf \textit{VTU-8B}} ($K=4$) & 112.6 & 8.88 & 16.6 \\
\rowcolor{bodygray}{\bf \textit{VTU-8B}} ($K=8$) & 114.1 & 8.77 & 16.6 \\
\rowcolor{white}{\bf \textit{VTU-8B}} ($K=16$) & 114.9 & 8.71 & 16.6 \\
\rowcolor{bodygray}{\bf \textit{VTU-8B}} ($K=32$) & 125.1 & 7.99 & 16.6 \\
\noalign{\hrule height 0.6pt}
\end{tabular}
\endgroup
\end{table}

\begin{table}[t]
\centering
\caption{Inference latency with and without visual token unfolding for the 2B and 8B models.}
\label{tab:latency_with_no_unfold}
\begingroup
\scriptsize
\setlength{\tabcolsep}{3pt}
\begin{tabular}{
    >{\centering\arraybackslash}m{\dimexpr0.36\linewidth-2\tabcolsep\relax}!{\vrule width 0.4pt}
    *{2}{>{\centering\arraybackslash}m{\dimexpr0.16\linewidth-2\tabcolsep\relax}}!{\vrule width 0.4pt}
    *{2}{>{\centering\arraybackslash}m{\dimexpr0.16\linewidth-2\tabcolsep\relax}}
}
\noalign{\hrule height 0.6pt}
\rowcolor{headergray}
 & \multicolumn{2}{c!{\vrule width 0.4pt}}{\textbf{2B}} & \multicolumn{2}{c}{\textbf{8B}} \\
\rowcolor{headergray}
\multirow{-2}{*}{\textbf{Task / Dataset}} & \textbf{No unfolding} & \bf \textit{VTU ($K=8$)} & \textbf{No unfolding} & \bf \textit{VTU ($K=8$)} \\
\noalign{\hrule height 0.4pt}
\rowcolor{white}
Single-query segmentation (s/query) & 0.0682 & 0.0689 (+0.0007) & 0.106 & 0.114 (+0.008) \\
\rowcolor{bodygray}
ADE20K (s/image) & 10.140 & 10.265 (+0.125) & 16.272 & 17.372 (+1.10) \\
\rowcolor{white}
PC-59 (s/image) & 4.042 & 4.081 (+0.039) & 6.415 & 6.898 (+0.483) \\
\rowcolor{bodygray}
PAS-20 (s/image) & 1.330 & 1.342 (+0.012) & 2.175 & 2.305 (+0.13) \\
\noalign{\hrule height 0.6pt}
\end{tabular}
\endgroup
\end{table}

\subsection{Limitations and Broader Impacts}

\textbf{Limitations.}
Our method constructs router supervision from ground-truth segmentation masks, but these spatial labels do not directly measure how much the fine-grained information at each location contributes to the final prediction. Learning more effective unfolding strategies therefore remains an open direction. Moreover, our experiments primarily use the 2B and 8B variants of InternVL3, applicability to other multimodal architectures and dynamic settings such as video requires further investigation. While {\bf \textit{VTU}} improves segmentation performance, it does not uniformly preserve the backbone’s general visual understanding capabilities. Performance declines on several VQA benchmarks suggest that segmentation-focused adaptation may favor spatial grounding over text recognition and knowledge-intensive reasoning. Better balancing these capabilities during joint training remains an important direction for future work.

\textbf{Broader Impacts.}
{\bf \textit{VTU}} has the potential to improve language-guided segmentation for applications such as interactive image editing, visual assistance, and robotic perception. However, it may inherit biases from pretrained models and produce incorrect masks under ambiguous instructions or distribution shifts, affecting the reliability of downstream actions. Fine-grained localization could also be misused for unauthorized surveillance. Practical deployment should therefore incorporate privacy safeguards, appropriate use restrictions, and human verification where necessary, particularly in high-risk settings.

\section{Expanded Qualitative Analysis}

\subsection{Visualization of Router Predictions}
\begin{figure}[t]
\centering
\includegraphics[width=0.8\linewidth]{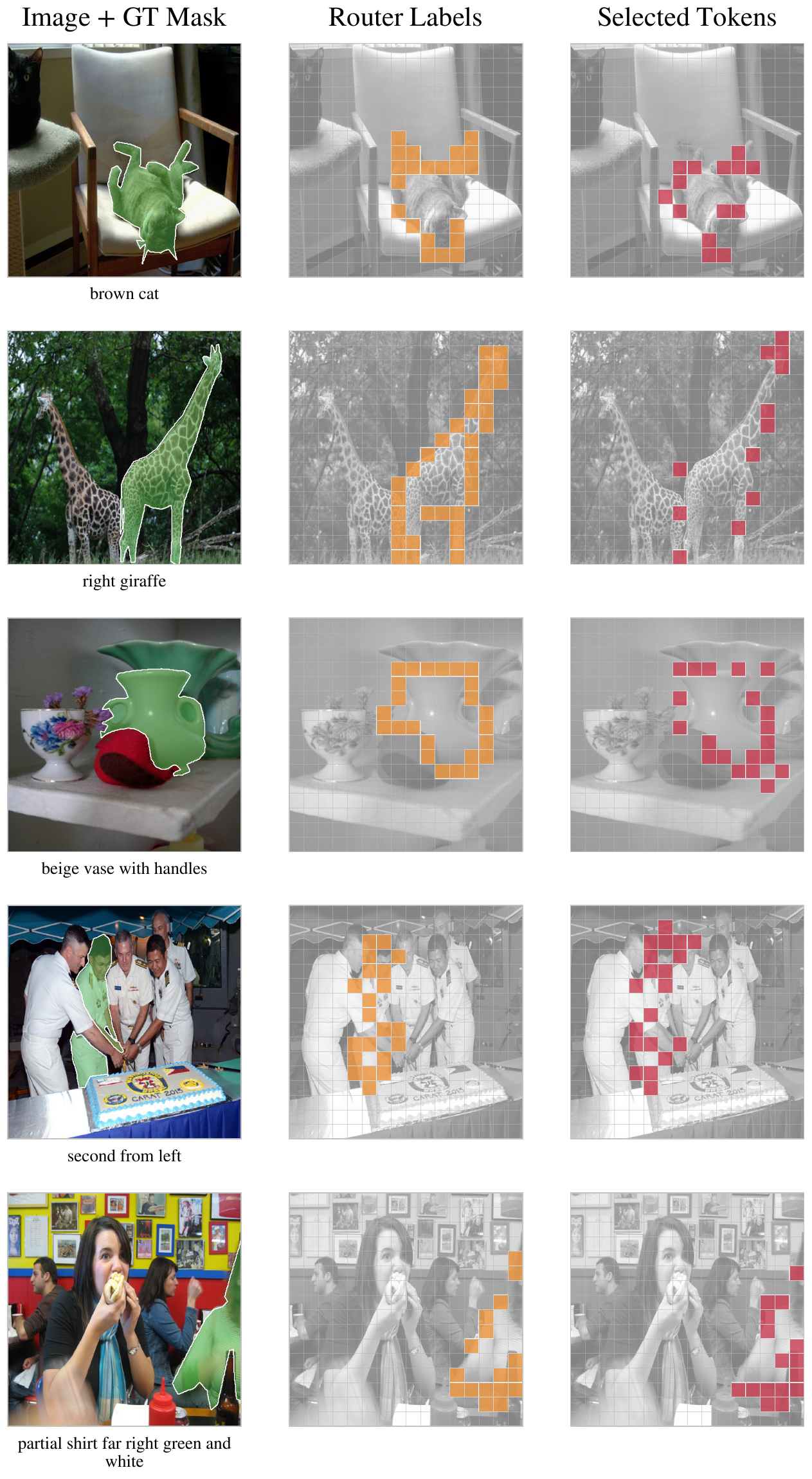}
\caption{Visualization of router predictions and router labels.}
\label{fig:app_router_prediction}
\end{figure}
We visualize router labels and selected visual tokens for different queries. As shown in \Figure~\ref{fig:app_router_prediction}, orange indicates the supervision labels, while red denotes the predicted selections. The selected locations primarily concentrate on the queried targets and their surrounding regions, covering local structures such as the cat’s limbs, the giraffe’s slender neck and legs, and the vase’s handles and contours. In scenes with overlapping people or partially visible targets, the router also focuses on the person or clothing region specified by the query rather than other visually salient subjects. Predicted selections do not exactly coincide with the supervision labels, and some extend into nearby background regions, revealing remaining localization errors. These examples illustrate query-guided region selection, allowing fine-grained visual information to be introduced at target-related locations without unfolding the entire image.

\begin{figure}[h]
\centering
\includegraphics[width=0.9\linewidth]{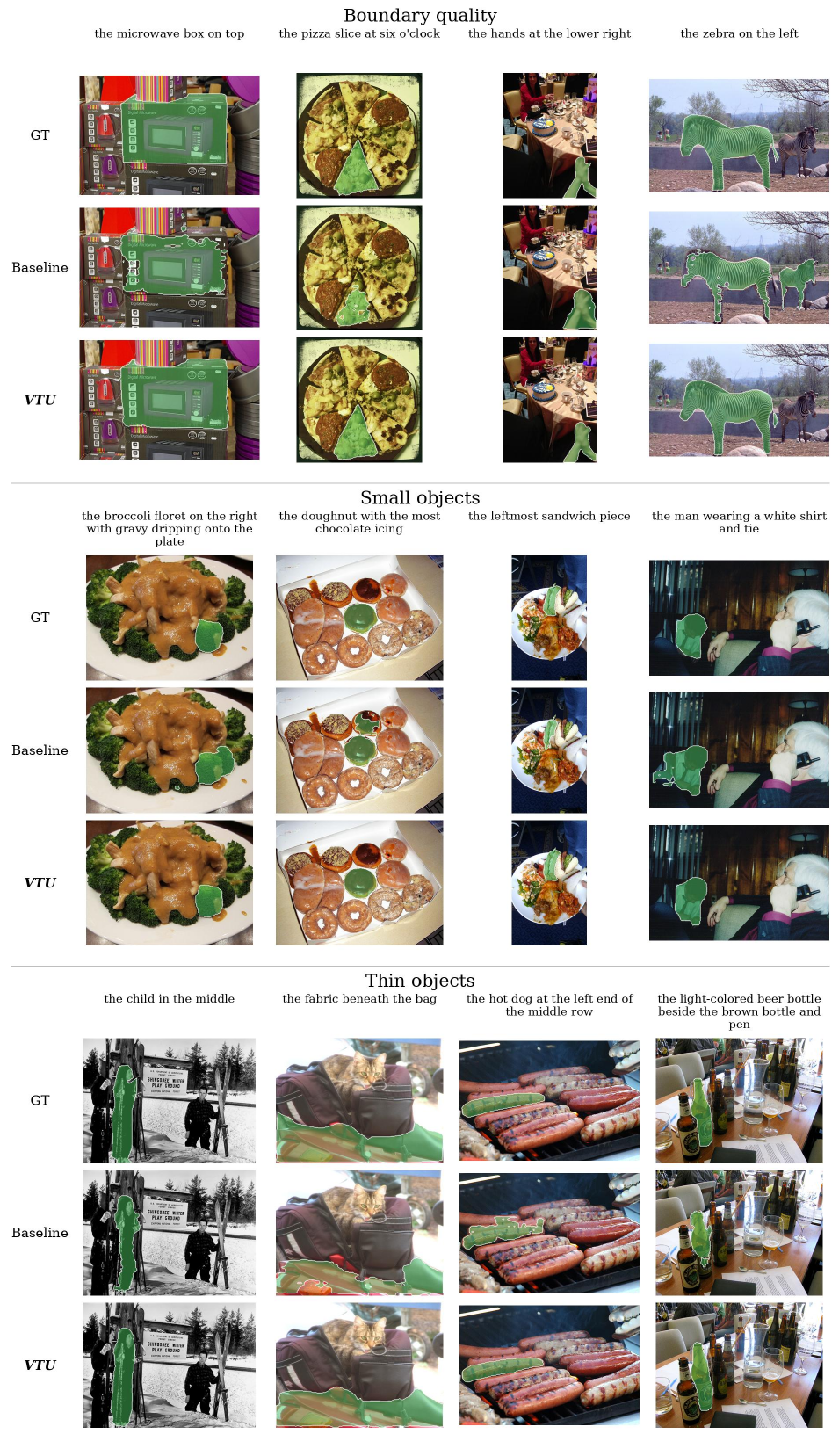}
\caption{Qualitative comparisons of boundary quality and segmentation of small and thin objects between SELF1E-2B and {\bf \textit{VTU-2B.}}}
\label{fig:app_boundary_small_thin}
\end{figure}
\subsection{Boundary Quality and Small/Thin Objects}
\label{app:boundary_small_thin}
We provide qualitative comparisons between SELF1E-SEG-2B and {\bf \textit{VTU-2B}}, alongside ground-truth masks, to illustrate differences in boundary quality and the segmentation of small and thin objects. As shown in Figure~\ref{fig:app_boundary_small_thin}, {\bf \textit{VTU}} more closely follows the contours of the microwave box and pizza slice, while reducing background leakage around the visible hands and the zebra. For small objects, it better separates the queried broccoli floret and doughnut from nearby food items, producing masks that more closely match the target extent. For thin objects, it better preserves the elongated shapes of the child, hot dog, and beer bottle, with fewer missing regions or extraneous predictions, and illustrates the benefits of fine-grained visual information for precise spatial delineation.

\subsection{More Segmentation Comparisons}
\begin{figure}[t]
\centering
\includegraphics[width=\linewidth]{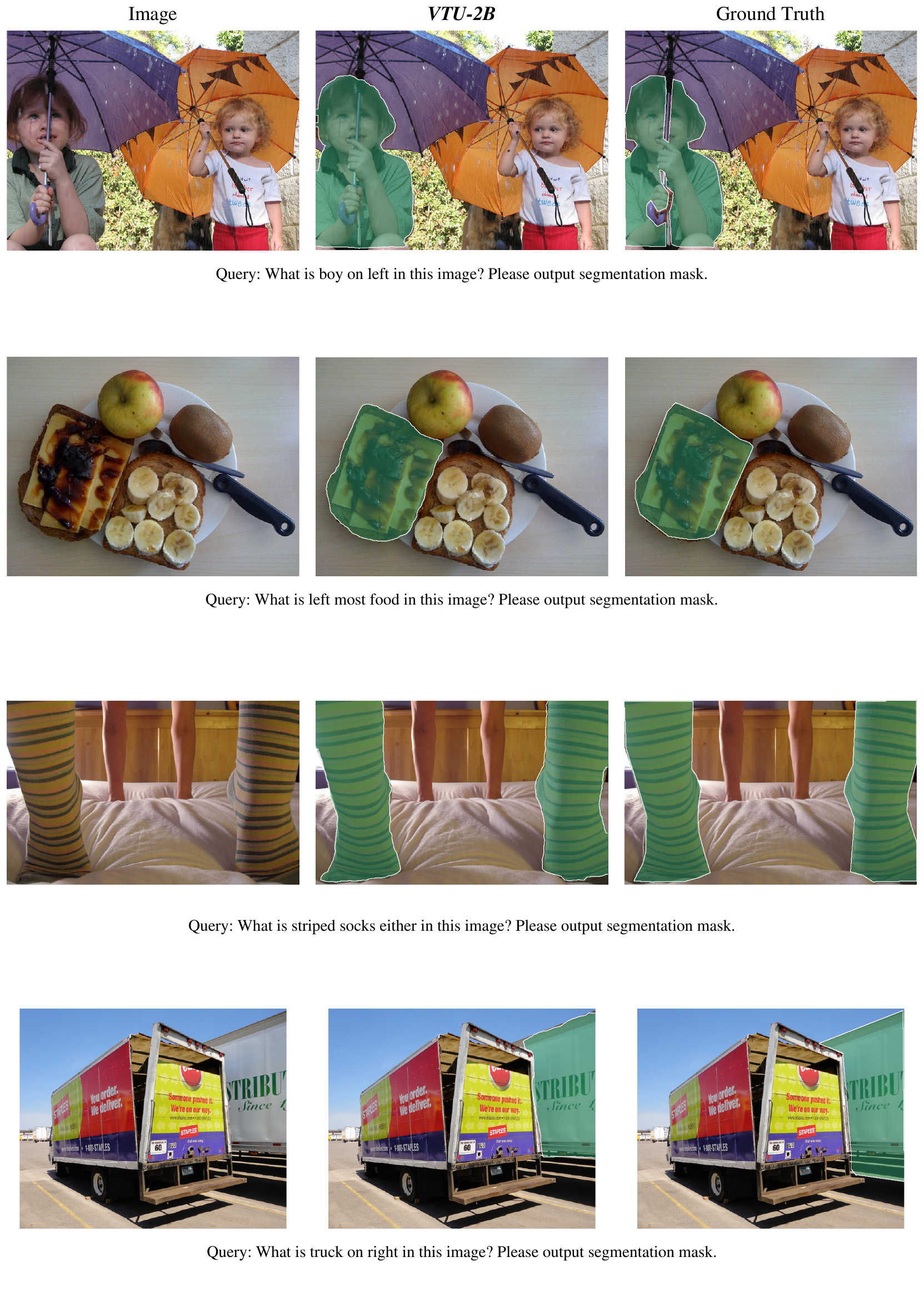}
\caption{Visualization of referring segmentation.}
\label{fig:app_referring_segmentation}
\end{figure}

\begin{figure}[t]
\centering
\includegraphics[width=\linewidth]{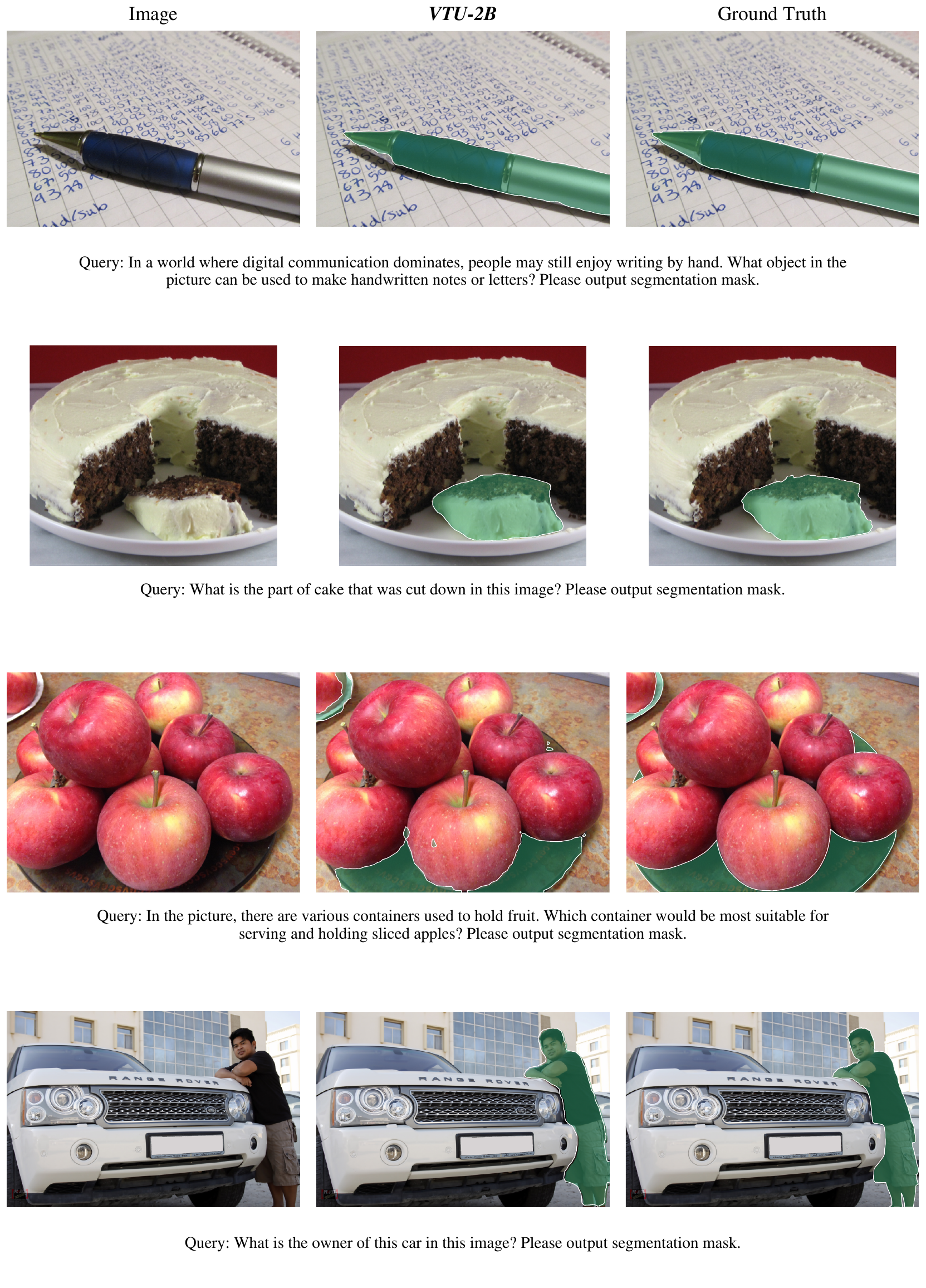}
\caption{Visualization of reasoning segmentation.}
\label{fig:app_reasoning_segmentation}
\end{figure}

\begin{figure}[t]
\centering
\includegraphics[width=\linewidth]{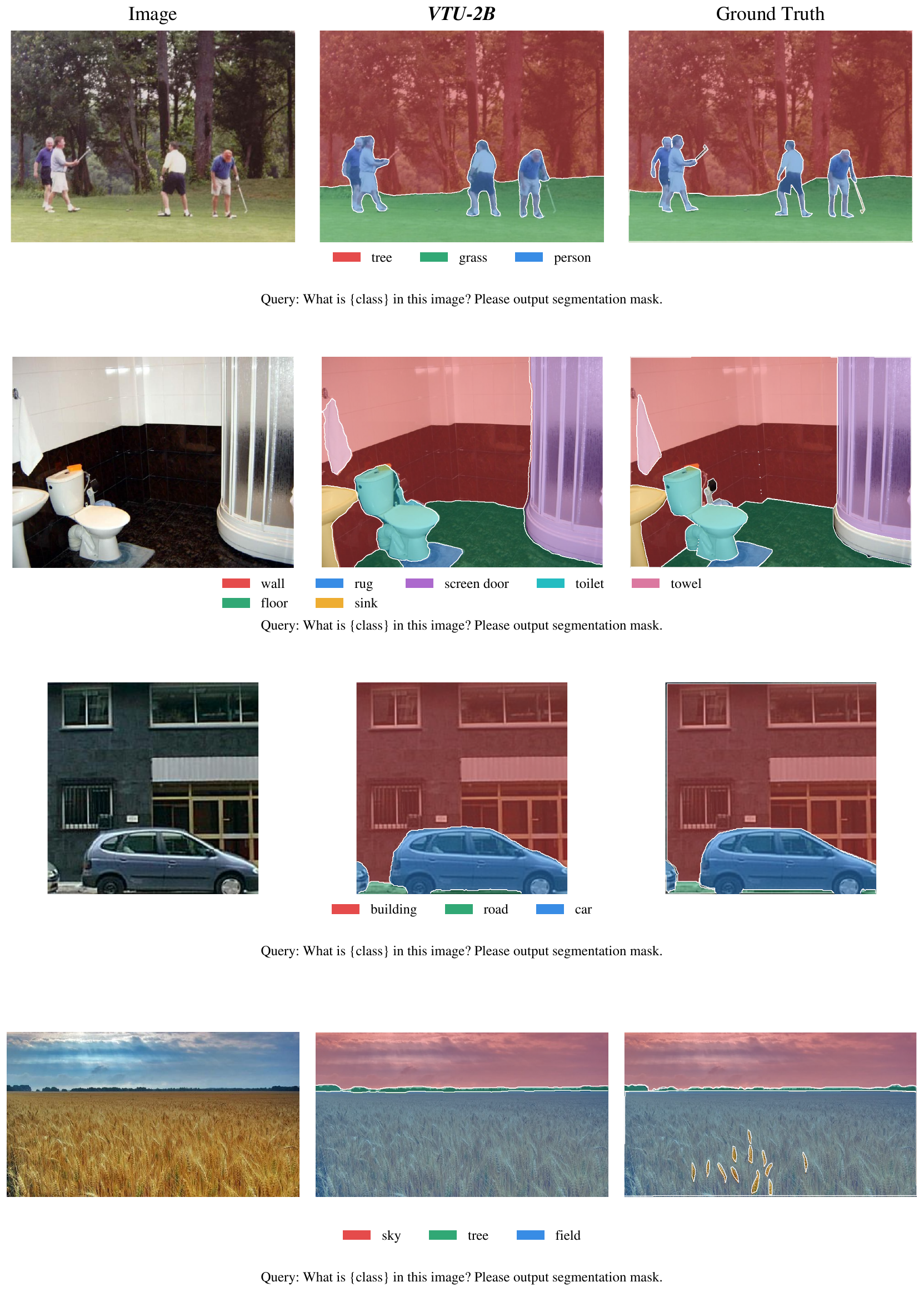}
\caption{Visualization of open-vocabulary semantic segmentation.}
\label{fig:app_ovss_segmentation}
\end{figure}

We present additional qualitative results of {\bf \textit{VTU-2B}} on referring segmentation, reasoning segmentation, and open-vocabulary semantic segmentation, alongside ground-truth masks.  As shown in \Figure~\ref{fig:app_referring_segmentation}, \ref{fig:app_reasoning_segmentation} and \ref{fig:app_ovss_segmentation}, for referring segmentation, the model distinguishes targets using spatial and appearance cues, such as the boy on the left, the partially occluded truck on the right, and both striped socks. For reasoning segmentation, it identifies targets from functional descriptions and contextual relationships, locating the pen described as an object for writing handwritten notes or letters and distinguishing the cut slice of cake from the remaining whole. For open-vocabulary semantic segmentation, the predictions largely capture the semantic layout of indoor and outdoor scenes, covering objects such as people and cars, as well as regions such as walls, grass, and sky. Nevertheless, discrepancies remain around small structures, occlusion boundaries, and local contours. These samples demonstrate that {\bf \textit{VTU}} can translate various language instructions into pixel-level predictions, and also reveal that there remains room for further improvement in the model's fine boundary reconstruction.


\end{document}